\documentclass[10pt,twocolumn,letterpaper]{article}

\usepackage[pagenumbers]{cvpr} 

\usepackage{stfloats}

\usepackage[ruled,vlined,linesnumbered]{algorithm2e}

\usepackage{tcolorbox}
\tcbuselibrary{breakable,listings}

\graphicspath{{fig/}}

\definecolor{cvprblue}{rgb}{0.21,0.49,0.74}
\usepackage[pagebackref,breaklinks,colorlinks,allcolors=cvprblue]{hyperref}

\def\confName{CVPR}
\def\confYear{2027}

\title{AgenticVCE: Explaining Black-Box Image Classifiers through Sequential Visual Counterfactual Explanations}

\author{
{\fontsize{10.95}{13}\selectfont
Chao Wang\textsuperscript{1,2}\quad
Chengan Che\textsuperscript{1,2}\quad
Jiayuan Huang\textsuperscript{1,2}\quad
Sophia Tsoka\textsuperscript{2}\quad
Luis C. Garcia-Peraza-Herrera\textsuperscript{1,2}}\\[4pt]
{\normalsize
\textsuperscript{1}Visual Understanding Research Group\qquad
\textsuperscript{2}Department of Informatics}\\[1pt]
{\normalsize King's College London, UK}
}

\newif\ifshowmainpaper
\showmainpapertrue

\begin{document}
\setlength{\dbltextfloatsep}{10pt plus 2pt minus 2pt}
\ifshowmainpaper
\makeatletter
\patchcmd{\@maketitle}{\vspace*{24pt}}{\vspace*{16pt}}{}{\PackageWarning{main}{Title spacing unchanged}}
\makeatother
\twocolumn[{
\renewcommand{\twocolumn}[1][]{#1}
\maketitle
\vspace{-5pt}
\begin{minipage}{\textwidth}
  \centering
  \captionsetup{skip=4pt,hypcap=false}
  \includegraphics[width=\linewidth]{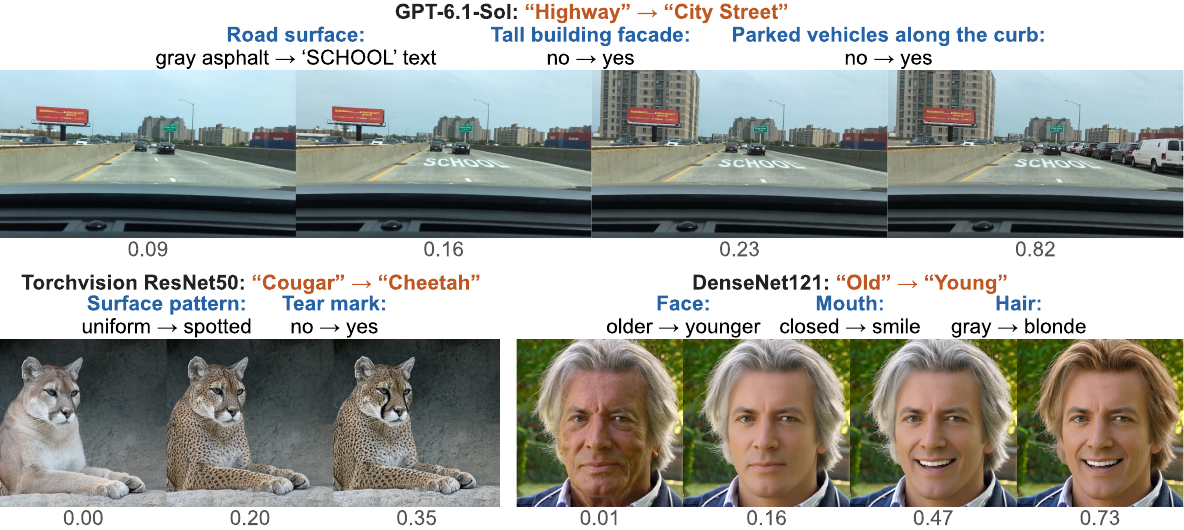}
  \captionof{figure}{\textbf{Sequential VCEs for image classifiers.}
  In each example, semantic interventions transform the original input (leftmost) into a final counterfactual (rightmost) that flips the classifier's prediction to the target class.
  Linking each intervention to the observed classifier response provides finer-grained local evidence for attributing prediction changes.
  Numbers indicate target-class prediction scores.}
  \label{fig:teaser}
\end{minipage}
\par\vspace{14pt}
}]

\begingroup
\renewcommand{\endabstract}{\par}
\enlargethispage{-1pt}
\begin{abstract}
Visual counterfactual explanations (VCEs) aim to explain image classifier decisions by applying minimal, semantically meaningful interventions to an input image to shift the classifier's prediction to a desired target class.
However, current state-of-the-art methods often rely on classifier gradients, requiring access to classifier weights and thus limiting their applicability to proprietary models.
Gradient-based optimization also carries the risk of producing adversarial perturbations that alter predictions without yielding semantically meaningful explanations.
Furthermore, when multiple visual factors change simultaneously, a final counterfactual alone offers limited evidence for attributing prediction changes to individual factors.
We formulate VCE generation as a history-based decision process that tests visual variables through semantic interventions, assessing their effects through classifier prediction scores.
These explicit interventions support black-box explanation while mitigating the risk of semantically uninformative adversarial solutions.
Interventions that sufficiently increase the target-class score while satisfying a similarity constraint are retained, forming a sequence from the original input to a final counterfactual.
Linking individual interventions to classifier responses provides fine-grained local evidence for decision attribution.
To automate this process, we build \textbf{AgenticVCE}, a training-free agentic framework comprising a Planner, an Executor, and a Verifier, orchestrated by a code-based Controller.
Experiments on ImageNet and BDD100K demonstrate black-box explanation, semantically meaningful interventions, and fine-grained attribution across diverse image classification tasks and target classifiers.
In a medical imaging case study, AgenticVCE identifies potential shortcuts in a classifier built on a frontier proprietary multimodal large language model.
\end{abstract}

\endgroup
\section{Introduction}
\label{sec:intro}


Modern image classification systems, spanning specialized deep vision backbones and commercial multimodal large language models (MLLMs), achieve strong predictive performance, yet the visual rationale behind their decisions often remains opaque.
This opacity hinders trustworthy deployment in high-stakes domains such as medical imaging and autonomous driving.
\textbf{Visual counterfactual explanation (VCE)} addresses this challenge through an intuitive \textit{what-if} question~\cite{boreiko2022sparse,augustin2022diffusion,guidotti2024counterfactual}: \textit{What semantic changes to an input image would cause a classifier to predict a different target class?}
Unlike saliency maps that highlight influential regions, VCEs actively test how visual modifications alter predictions, offering concrete evidence for both explaining individual decisions and auditing classifiers for spurious shortcuts~\cite{boreiko2022sparse,weng2024fast,wang2026back}.

However, existing VCE methods face several limitations that restrict their practical applicability.
First, many VCE methods~\cite{boreiko2022sparse,jeanneret2022diffusion,jeanneret2023adversarial,augustin2022diffusion,augustin2024dig,sobieski2024rethinking,Guo_2026_CVPR} rely on classifier gradients to guide counterfactual generation, \textbf{requiring access to internal weights}.
The need for internal access prevents their application to image classification systems used in some current studies~\cite{hou2025assessing,chen2024sharegpt4v,achmann2025gpt}, which are built on proprietary image classifiers or closed-source MLLMs and provide access only to prediction outputs.
Moreover, gradient-guided VCE generation in pixel or generative latent spaces can be \textbf{susceptible to adversarial solutions} that alter predictions without semantically meaningful visual changes~\cite{boreiko2022sparse,weng2024fast}.
Second, relying solely on the final counterfactual state of the input image \textbf{does not ensure a faithful explanation} of the classifier's behavior.
When multiple visual factors change simultaneously, a final counterfactual image alone provides limited evidence for attributing the prediction change to specific semantic factors~\cite{sobieski2024rethinking}.
For example, if both foreground appearance and background content are modified during VCE generation, the final prediction flip cannot establish whether the background modification influenced the classifier's response or was merely an incidental change.
%
%
Together, these limitations motivate a black-box VCE framework that supports faithful explanations of classifier behavior.

We draw inspiration from scientific inquiry, where researchers investigate a system through observations, hypotheses, deductive reasoning, and experiments, even when its underlying mechanisms are inaccessible.
VCE generation can follow a similar process: we hypothesize that a visual variable influences the classifier's decision, predict how a specific intervention would move its output toward the target class, and test this deductive prediction through experiments.
Each experiment applies the specified edit to the input image and queries the target classifier with the edited image. An increase in the target-class score provides evidence supporting the hypothesis and its deductive prediction.
Interventions that increase the target-class score are retained, while those that do not are discarded. This process repeats until the classifier's decision changes to the target class.
The retained interventions accumulate into an interpretable path along which the input image progressively transitions from its original state toward a counterfactual, yielding a \textbf{sequential VCE}.
Compared with single-shot VCEs, which explain classifier behavior by contrasting the original and final counterfactual images, sequential VCEs decompose this transformation into targeted edits designed to isolate individual visual variables.
Linking each verified edit to its observed target-class score gain provides finer-grained evidence for attributing prediction changes to specific semantic interventions.

In this work, we propose \textbf{AgenticVCE}, a multi-agent framework that generates sequential VCEs with access to the target image classifier limited to predictions.
The framework comprises three MLLM-based agents, \textbf{Planner}, \textbf{Executor}, and \textbf{Verifier}.
Given an original input image and any reference image classified as the target class by the target classifier, the three agents collaborate to generate sequential VCEs through multiple rounds of experimentation.
At each round, the Planner compares the most recently accepted image, or the original input in the first round, with the reference image and uses inductive reasoning, hypothesis formation, and deductive reasoning to specify a semantic intervention for testing.
The Executor translates this intervention specification into an image editing instruction and invokes a diffusion-based editing tool to generate a candidate counterfactual.
The Verifier checks whether the planned intervention is faithfully realized in the candidate. Verified candidates are submitted to the target classifier for evaluation, while failed checks prompt repair feedback to guide the Executor in generating new candidates.
The target classifier serves as the environment with which the agents interact, providing prediction-score feedback on verified counterfactual candidates.
The intervention is retained in the input image only if the verified candidate increases the target-class score by more than a prescribed threshold and satisfies a similarity constraint relative to the original image, as measured by SSIM~\cite{wang2004image}. Otherwise, the intervention is discarded.
The loop continues until the target-class score for the edited input image becomes the highest among all class scores.
Ultimately, accepted counterfactual candidates, in which the tested interventions are retained, form a sequential VCE (Figure~\ref{fig:teaser}), providing an interpretable path from the original input to the final counterfactual and evidence of the classifier's local decision behavior.

Our main contributions are summarized as follows:
\begin{itemize}
    \item We introduce \textbf{AgenticVCE}, a \textbf{black-box} and \textbf{training-free} approach that can generate VCEs without access to classifier weights. This makes it applicable to proprietary image classification systems.
    \item We introduce \textbf{sequential VCEs} that decompose the transition from the original input to a counterfactual into a sequence of verified semantic interventions. By linking each intervention to its observed target-class score gain, these sequences provide finer-grained evidence for attributing prediction changes to specific visual variables.
    \item We construct \textbf{semantic interventions} in natural language and realize them through instruction-guided image editing. Explicit intervention specifications and semantic verification constrain counterfactual changes to interpretable visual transformations.
\end{itemize}

\section{Related Work}
\label{sec:related_work}


\subsection{Counterfactual Explanations}
\label{sec:counterfactual_explanations}

Counterfactual explanations (CEs), popularized by the seminal work of Wachter et al.~\cite{wachter2018counterfactual}, aim to identify minimal changes to an input that alter a model's prediction, offering both an explanation of a decision and guidance for changing its outcome.
Early research~\cite{russell2019efficient,mothilal2020explaining} largely focused on tabular classifiers, examining which changes to input features could alter their predictions.
A widely used example is bank loan approval~\cite{wachter2018counterfactual,verma2024counterfactual}, where a rejected applicant might be informed that a higher income or a younger age would change the model's decision from rejection to approval.
Such counterfactual changes help explain the target model's local behavior by identifying input features whose modification can alter its decision.
However, not all prediction-changing modifications, such as reducing one's age, are actionable for users, making the resulting feedback potentially infeasible to implement.
This concern connects CEs with algorithmic recourse~\cite{verma2024counterfactual}, motivating research on actionable variables, intervention feasibility, and causal dependencies between features~\cite{karimi2021algorithmic}.
Moreover, identifying a counterfactual input does not specify how to reach it: users may need to implement changes incrementally, moving through intermediate states rather than realizing all changes at once.
Sequential counterfactual approaches~\cite{verma2022amortized} address this need by constructing ordered action sequences from the original input toward a counterfactual, accounting for feature interactions and intervention consequences to provide step-by-step guidance.
These developments have broadened the notion of a useful counterfactual explanation, with validity, actionability, sparsity, plausibility, and causality emerging as key desiderata~\cite{verma2024counterfactual}.

\subsection{Visual Counterfactual Explanations}
\label{sec:visual_counterfactual_explanations}

CEs were subsequently extended to image-based models, giving rise to VCEs~\cite{boreiko2022sparse,jeanneret2022diffusion,augustin2022diffusion}.
Early approaches explored decision-changing modifications through region replacement~\cite{Goyal2019} and adversarial perturbations~\cite{boreiko2022sparse}.
However, such modifications often lacked visual plausibility and semantic interpretability.
To address these limitations, generative approaches adopted VAEs~\cite{rodriguez2021beyond} and GANs~\cite{khorram2022cycle} for counterfactual editing in pixel or latent spaces, producing more plausible and meaningful image modifications.
The emergence of diffusion models~\cite{song2020improved,ho2020denoising} further advanced VCE generation toward higher visual fidelity.
A common strategy~\cite{jeanneret2022diffusion,augustin2022diffusion,weng2024fast,sobieski2024rethinking,Guo_2026_CVPR} uses gradients backpropagated through the target classifier to guide counterfactual image generation.
Although these methods can produce insightful VCEs, they require access to the classifier's architecture and parameters for gradient computation, which can become increasingly expensive as target classifiers grow in size.
These limitations have motivated black-box VCE approaches that generate explanations without access to classifier internals.
However, existing black-box approaches still face several challenges.
TiME~\cite{jeanneret2024text}, GCD~\cite{sobieski2024global}, and LeapFactual~\cite{cao2025leapfactual} require task-specific learning, incurring additional data collection and training costs.
FreeMCG's~\cite{Kim_2025_CVPR} evaluation is limited to source--target class pairs close in the WordNet hierarchy, leaving its effectiveness on semantically distant transitions unexplored.
V-CECE's~\cite{spanos2025vcece} predefined object-level concepts and editing operations restrict semantic flexibility, while its decision-based feedback cannot establish whether every intermediate edit contributes to the target prediction.

\section{Methodology}
\label{sec:methodology}


\begin{figure*}[!t]
  \centering
  \includegraphics[width=1.0\linewidth]{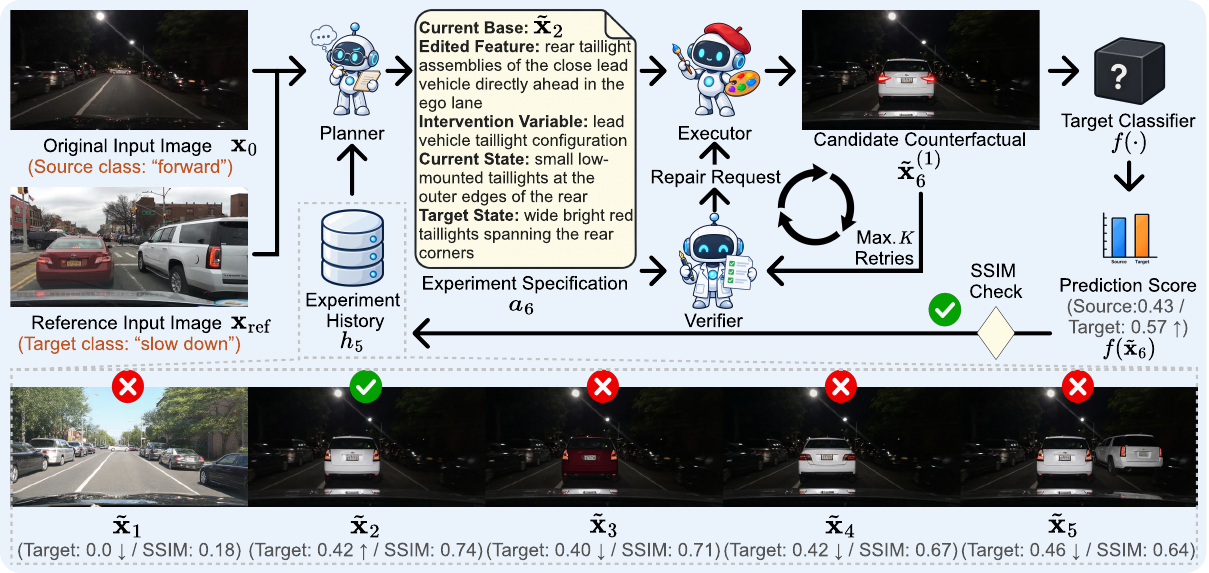}
  \caption{\textbf{The architecture and workflow of AgenticVCE.}
  The Planner proposes a semantic intervention based on the current image, target-class reference, and experimental history.
  The Executor edits the image, and the Verifier checks the edit and guides repairs.
  The Controller accepts verified candidates that meet the SSIM constraint and increase the target-class score by more than $\epsilon$.
  Here, $\epsilon=0.05$, and $\uparrow$ and $\downarrow$ denote $\Delta_t>\epsilon$ and $\Delta_t\le\epsilon$, respectively.
  Both accepted and rejected interventions (bottom) inform subsequent planning.}
  \label{fig:scheme}
\end{figure*}

\subsection{Preliminaries: MLLM-based Agents}
\label{sec:preliminaries}

MLLM-based agents use MLLMs as their perception and reasoning core to pursue tasks through interaction with an external environment~\cite{wang2024survey,xie2025large}.
Guided by task instructions and system prompts, they interpret observations, select actions, and incorporate environment feedback and execution results from available tools into subsequent decisions.
Observations can take the form of images, textual descriptions, or numerical values.

Formally, let $g$ denote the task goal, $p$ the system prompt, and $\mathcal{T}$ the available tool set.
At interaction step $t$, the agent selects an action conditioned on its observation--action history:
\begin{equation}
\begin{aligned}
h_{t-1} &= (o_0,a_1,o_1,\ldots,a_{t-1},o_{t-1}),\\
a_t &\sim \pi_\theta(\,\cdot\mid p,g,h_{t-1},\mathcal{T}),
\end{aligned}
\label{eq:agent_policy}
\end{equation}
where $o_0$ is the initial observation, $o_{t-1}$ is the most recent observation, and $\pi_\theta$ is a decision policy instantiated by the MLLM.
Actions can comprise tool calls or structured responses.
Executing $a_t$ produces environment feedback in observation $o_t$, which is appended to the history together with $a_t$ to form $h_t$ and inform subsequent decisions.

In ReAct~\cite{yao2022react}, an agent reasons about what to do next, takes an action, and uses the resulting observation to inform its next decision.
During reasoning, the agent interprets the available observations and interaction history to assess progress and select its next action.
The action is executed through an available tool or environment interface, after which the action and resulting observation are added to the interaction history for the next cycle.
This feedback loop allows the agent to check the outcomes of its actions and revise its plan as new evidence becomes available, continuing until a termination condition is met.

For complex tasks, multiple agents can be assigned complementary responsibilities through role-specific system prompts and coordinated exchanges of information~\cite{li2023camel,hong2024metagpt}.
%
%

\subsection{AgenticVCE}
\label{sec:agenticvce}

\noindent\textbf{Task Formulation.}
Given an original image $\mathbf{x}_0$, a reference image $\mathbf{x}_{\mathrm{ref}}$, and a black-box classifier $f$, AgenticVCE formulates VCE generation as a history-based decision process in which the input image evolves through a sequence of states $(\mathbf{x}_0,\mathbf{x}_1,\ldots,\mathbf{x}_T=\mathbf{x}')$, transitioning from the original input to a counterfactual.
Let $f_c(\mathbf{x})$ denote the classifier score for class $c$, and $\hat y(\mathbf{x})=\arg\max_c f_c(\mathbf{x})$.
The source and target classes are defined as $y_{\mathrm{src}}=\hat y(\mathbf{x}_0)$ and $y_{\mathrm{tgt}}=\hat y(\mathbf{x}_{\mathrm{ref}})$, respectively.
The reference image provides visual clues about the target class and can be any example classified as $y_{\mathrm{tgt}}$ by $f$.
Through a sequence of semantic interventions $(a_1,\ldots,a_T)$, the framework seeks a counterfactual $\mathbf{x}'$ satisfying
\begin{equation}
\hat y(\mathbf{x}')=y_{\mathrm{tgt}},\quad \text{s.t.}\quad d(\mathbf{x}_0,\mathbf{x}')\le\delta,
\label{eq:vce_goal}
\end{equation}
where $d$ measures image dissimilarity and $\delta$ bounds the permissible deviation from the original input.
Three MLLM-based agents, instantiated through role-specific prompts, are coordinated by a code-based Controller to plan, execute, and verify these interventions.
The overall architecture and workflow are illustrated in Figure~\ref{fig:scheme}.
The agent prompts and pseudocode are provided in the Appendix.

\noindent\textbf{Planner.}
The Planner serves as the framework's core for reasoning and intervention planning.
At round $t$, it observes the current image $\mathbf{x}_{t-1}$ and the reference image $\mathbf{x}_{\mathrm{ref}}$, and draws inductive inferences from the experimental history $h_{t-1}$, which records previous interventions and their observed outcomes.
It hypothesizes which visual feature variable sustains source-class support or limits target-class support, then derives a testable deductive prediction specifying how changing that variable would increase the target-class score.
This prescribed, explicit reasoning procedure culminates in an action specification:
\begin{equation}
a_t\sim\pi_\theta\!\left(
\,\cdot\mid\mathbf{x}_{t-1},\mathbf{x}_{\mathrm{ref}},h_{t-1}
\right).
\label{eq:planner}
\end{equation}
For a single-variable intervention, the action specification takes the form
\begin{equation}
a_t=\bigl(r_t,v_t,s_t^{\mathrm{cur}},s_t^{\mathrm{tar}}\bigr),
\label{eq:manipulation}
\end{equation}
where $r_t$ denotes the object or region to edit, $v_t$ the intervention variable, and $s_t^{\mathrm{cur}}$ and $s_t^{\mathrm{tar}}$ its current and intended states.
Single-variable interventions are preferred, while joint interventions explicitly specify multiple such manipulations.

\noindent\textbf{Executor.}
The Executor translates the action specification $a_t$ into a natural-language editing instruction $u_t$, then invokes an instruction-guided image editing tool based on an off-the-shelf image diffusion model to implement the Planner's proposed semantic intervention and generate a candidate counterfactual $\tilde{\mathbf{x}}_t^{(k)}$.
Together, instruction generation and tool execution instantiate a candidate transition:
\begin{equation}
\tilde{\mathbf{x}}_t^{(k)}
\sim\mathcal T_\theta\!\left(
\,\cdot\mid\mathbf{x}_{t-1},a_t,\mathbf{x}_{\mathrm{ref}},
z_t^{(k-1)}
\right),
\label{eq:executor}
\end{equation}
where $k$ indexes execution attempts and $z_t^{(k-1)}$ contains the previous failed candidate and the Verifier's repair suggestions, with $z_t^{(0)}=\varnothing$ for the initial attempt.
The editing instruction specifies the intended manipulation and the visual attributes to preserve.
When verification fails, the Executor uses this feedback to revise the instruction and regenerate the candidate from the same base image $\mathbf{x}_{t-1}$, keeping the action specification unchanged.
This repair loop continues until verification succeeds or the execution budget is exhausted.

\noindent\textbf{Verifier.}
The Verifier assesses whether a candidate faithfully implements the specified semantic intervention, providing a basis for interpreting the classifier's subsequent response.
For each execution attempt $k$, it compares the candidate $\tilde{\mathbf{x}}_t^{(k)}$ with its editing base $\mathbf{x}_{t-1}$, guided by the action specification $a_t$ and the reference image.
Verification proceeds through three checks. \textbf{Edit locality} examines unintended changes outside the specified object or region, while \textbf{variable coherence} examines unintended changes to non-target attributes within it. \textbf{Target fulfillment} assesses whether the specified current-to-target transition has been realized.
The Controller regards an execution as valid only when all three checks pass:
\begin{equation}
q_t^{(k)}=
q_{t,\mathrm{loc}}^{(k)}
\land q_{t,\mathrm{coh}}^{(k)}
\land q_{t,\mathrm{ful}}^{(k)},
\label{eq:verification}
\end{equation}
where $q_{t,\mathrm{loc}}^{(k)}$, $q_{t,\mathrm{coh}}^{(k)}$, and $q_{t,\mathrm{ful}}^{(k)}$ are binary pass indicators for edit locality, variable coherence, and target fulfillment, respectively, and $q_t^{(k)}\in\{0,1\}$ denotes overall execution validity, with $1$ indicating valid execution and $0$ otherwise.
On failure, the Verifier provides visual evidence and repair suggestions, which accompany the failed candidate in the repair context $z_t^{(k)}$ supplied to the Executor.

\noindent\textbf{Environment.}
The target classifier $f$ serves as the black-box environment, providing prediction scores that inform state updates and subsequent intervention planning.
Let $\tilde{\mathbf{x}}_t$ and $q_t$ denote the candidate and verification result from the final execution attempt in round $t$.
The Controller evaluates the target-class score gain relative to the current image state:
\begin{equation}
\Delta_t=
f_{y_{\mathrm{tgt}}}(\tilde{\mathbf{x}}_t)
-f_{y_{\mathrm{tgt}}}(\mathbf{x}_{t-1}).
\label{eq:score_change}
\end{equation}
Image dissimilarity is measured against the original input as $d(\mathbf{x}_0,\tilde{\mathbf{x}}_t)=1-\operatorname{SSIM}(\mathbf{x}_0,\tilde{\mathbf{x}}_t)$.
A candidate is accepted only if the intervention passes verification, increases the target-class score beyond a prescribed minimum gain $\epsilon$, and satisfies the dissimilarity constraint:
\begin{equation}
b_t=
\mathbf{1}[q_t=1]\,
\mathbf{1}[\Delta_t>\epsilon]\,
\mathbf{1}[d(\mathbf{x}_0,\tilde{\mathbf{x}}_t)\le\delta],
\label{eq:acceptance}
\end{equation}
where $\mathbf{1}[\cdot]$ equals $1$ if the condition holds and $0$ otherwise.
The image state is updated accordingly:
\begin{equation}
\mathbf{x}_t=
\begin{cases}
\tilde{\mathbf{x}}_t,&b_t=1,\\
\mathbf{x}_{t-1},&b_t=0.
\end{cases}
\label{eq:state_update}
\end{equation}
Regardless of acceptance, the Controller appends the intervention and its observed outcome to the experimental history:
\begin{equation}
h_t=\bigl(h_{t-1},a_t,o_t\bigr),
\label{eq:history_update}
\end{equation}
where $o_t$ comprises the generated candidate, verification results, classifier responses, image dissimilarity, and acceptance decision.
Structured summaries of this record are supplied to the Planner, allowing both accepted and rejected experiments to inform subsequent decisions.
The loop terminates when an accepted state satisfies the counterfactual conditions and reaches a prescribed target-class score threshold, or when the round budget is exhausted.


\section{Experiments \& Results}
\label{sec:experiments}

\setlength{\dblfloatsep}{6pt plus 2pt minus 2pt}
\setlength{\dbltextfloatsep}{6pt plus 2pt minus 2pt}
\setlength{\textfloatsep}{6pt plus 2pt minus 2pt}
\setcounter{topnumber}{1}

\begin{figure*}[!t]
  \centering
  \includegraphics[width=\linewidth]{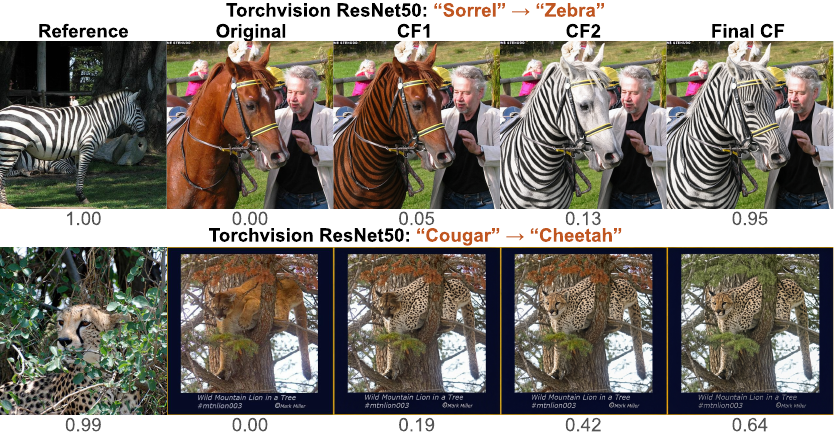}
  \caption{\textbf{Sequential VCEs on ImageNet.}
  CF denotes counterfactual.
  In the Sorrel-to-Zebra example, successive changes to coat pattern, coat color, and facial markings increase ResNet50's target-class score from 0.00 to 0.95.
  In the Cougar-to-Cheetah example, a background edit further increases the score from 0.42 to 0.64 after changes to the animal's appearance.
  The intermediate states link individual semantic interventions to classifier responses, providing finer-grained evidence for decision attribution than an original--final comparison alone.
  The leftmost images are target-class references, and numbers indicate target-class prediction scores.}
  \label{fig:qual_res_inet}
\end{figure*}


\subsection{Experimental Setup}
\label{sec:experimental_setup}

\noindent\textbf{Datasets.}
We conduct quantitative and qualitative evaluations on three benchmark datasets: ImageNet~\cite{deng2009imagenet}, CelebA-HQ~\cite{karras2017progressive}, and BDD100K~\cite{yu2020bdd100k}.
Results on CelebA-HQ are presented in the Appendix.
We additionally present an application case study on CheXpert~\cite{irvin2019chexpert} to illustrate the use of AgenticVCE for model debugging.

\noindent\textbf{Target Classifiers.}
To facilitate comparison with existing methods, we use the DenseNet121 classifiers released with STEEX~\cite{jacob2022steex} for CelebA-HQ and BDD100K, and Torchvision's pretrained ResNet50 for ImageNet.
Results for additional classifier architectures are reported in the Appendix.
For CNN- and ViT-based image classifiers, we obtain prediction scores by applying softmax to multiclass logits or sigmoid to the logit of each binary classification head.
The MLLM-based classifiers used in our experiments are built on GPT-series models accessed through OpenAI's official API.
For these classifiers, a fixed prompt instructs the model to independently assess the visible evidence for each class in a task-specific label set and return continuous scores in $[0,1]$ according to a predefined scoring rubric.
The prompts used for the MLLM-based classifiers are provided in the Appendix.

\noindent\textbf{Evaluation Metrics.}
We follow the evaluation protocol of MaskDiME~\cite{Guo_2026_CVPR} and report FR, FID~\cite{heusel2017gans}, sFID~\cite{jeanneret2023adversarial}, $S^3$~\cite{jeanneret2023adversarial}, and COUT~\cite{khorram2022cycle}.

\noindent\textbf{Implementation Details.}
All agents in AgenticVCE share the same MLLM inference service, with the open-weight DeepSeek-V4.1-Flash-1017~\cite{xu2026deepseek} serving as the underlying model.
The Executor uses the open-weight Qwen-Image-2.1~\cite{teamqwen} as its image editing tool.
For each input, we allow up to 30 rounds per run and try dissimilarity budgets $\delta\in\{0.5,0.6,0.7\}$ in increasing order.
If no final counterfactual is found within 30 rounds, we rerun the framework with the next larger $\delta$, progressively relaxing the dissimilarity constraint.
We stop at the first successful run and declare failure only if all three runs are unsuccessful.
In the ImageNet Sorrel--Zebra experiment, final counterfactuals are obtained within 10 rounds for 2,389 of 2,600 samples (91.9\%).

\subsection{Results Analysis \& Discussion}
\label{sec:results_analysis_discussion}

\begingroup
\makeatletter
\let\ftype@table\ftype@figure
\makeatother
\begin{table*}[!t]
  \centering
  \caption{\textbf{Quantitative results on ImageNet} for the Sorrel $\leftrightarrow$ Zebra, Persian Cat $\leftrightarrow$ Egyptian Cat, and Cougar $\leftrightarrow$ Cheetah class pairs. Baseline results are reproduced from Table~3 of MaskDiME~\cite{Guo_2026_CVPR}. Best reported results are shown in \textbf{bold}. $^{\dagger}$ denotes results originally reported by RCSB.}
  \label{tab:imagenet_comparison}
  \begingroup
  \setlength{\tabcolsep}{3pt}
  \renewcommand{\arraystretch}{1.08}
  \resizebox{\textwidth}{!}{%
    \begin{tabular}{@{}lc*{15}{r}@{}}
      \toprule
      & & \multicolumn{5}{c}{Sorrel $\leftrightarrow$ Zebra} & \multicolumn{5}{c}{Persian Cat $\leftrightarrow$ Egyptian Cat} & \multicolumn{5}{c}{Cougar $\leftrightarrow$ Cheetah} \\
      \cmidrule(lr){3-7}\cmidrule(lr){8-12}\cmidrule(lr){13-17}
      Method & Black-Box & FR(\%)$\uparrow$ & FID$\downarrow$ & sFID$\downarrow$ & $S^3\uparrow$ & COUT$\uparrow$
             & FR(\%)$\uparrow$ & FID$\downarrow$ & sFID$\downarrow$ & $S^3\uparrow$ & COUT$\uparrow$
             & FR(\%)$\uparrow$ & FID$\downarrow$ & sFID$\downarrow$ & $S^3\uparrow$ & COUT$\uparrow$ \\
      \midrule
      DiME$^{\dagger}$~\cite{jeanneret2022diffusion} & $\times$ & 0.0 & 222.9 & 243.2 & 0.19 & -0.31 & 0.0 & 322.8 & 352.1 & 0.44 & -0.05 & 0.0 & 268.2 & 292.0 & 0.11 & -0.16 \\
      ACE $\ell_1$~\cite{jeanneret2023adversarial} & $\times$ & 47.0 & 84.5 & 122.7 & 0.92 & -0.45 & 85.0 & 93.6 & 156.7 & 0.85 & 0.25 & 77.0 & 70.2 & 100.5 & 0.91 & 0.02 \\
      ACE $\ell_2$~\cite{jeanneret2023adversarial} & $\times$ & 81.0 & 67.7 & 98.4 & 0.90 & -0.25 & 97.0 & 107.3 & 160.4 & 0.78 & 0.34 & 95.0 & 74.1 & 102.5 & 0.88 & 0.12 \\
      LDCE-cls~\cite{farid2023latent} & $\times$ & 88.0 & 84.2 & 107.2 & 0.78 & -0.06 & 99.0 & 102.7 & 140.7 & 0.63 & 0.52 & \textbf{100.0} & 71.0 & 91.8 & 0.62 & 0.51 \\
      LDCE-txt~\cite{farid2023latent} & $\times$ & 81.0 & 82.4 & 107.2 & 0.71 & -0.21 & 99.0 & 121.7 & 162.4 & 0.61 & 0.56 & 98.0 & 91.2 & 117.0 & 0.59 & 0.34 \\
      FastDiME$^{\dagger}$~\cite{weng2024fast} & $\times$ & 14.0 & 96.5 & 103.5 & 0.22 & -0.44 & 20.0 & 193.6 & 207.1 & 0.10 & 0.01 & 18.0 & 133.0 & 141.1 & 0.12 & -0.11 \\
      DVCE$^{\dagger}$~\cite{augustin2022diffusion} & $\times$ & 57.8 & 33.1 & 43.9 & 0.62 & -0.21 & 98.5 & 46.6 & 59.2 & 0.59 & 0.60 & 99.0 & 46.9 & 54.1 & 0.70 & 0.49 \\
      RCSB~\cite{sobieski2024rethinking} & $\times$ & 94.7 & \textbf{8.0} & \textbf{16.2} & 0.88 & 0.74 & \textbf{100.0} & \textbf{23.0} & \textbf{40.0} & \textbf{0.87} & \textbf{0.92} & \textbf{100.0} & \textbf{17.2} & \textbf{26.6} & 0.92 & \textbf{0.92} \\
      MaskDiME~\cite{Guo_2026_CVPR} & $\times$ & \textbf{99.7} & 32.5 & 39.7 & \textbf{0.94} & \textbf{0.85} & \textbf{100.0} & 36.2 & 50.1 & \textbf{0.87} & 0.89 & \textbf{100.0} & 37.4 & 46.3 & \textbf{0.93} & \textbf{0.92} \\
      \midrule
      AgenticVCE (Ours) & $\checkmark$ & 99.36 & 79.03 & 85.9 & 0.20 & 0.63 & 89.36 & 42.60 & 57.8 & 0.53 & 0.17 & 93.27 & 45.68 & 54.7 & 0.35 & 0.28 \\
      \bottomrule
    \end{tabular}%
  }
  \endgroup
\end{table*}

\begin{figure*}[!t]
  \centering
  \includegraphics[width=\linewidth]{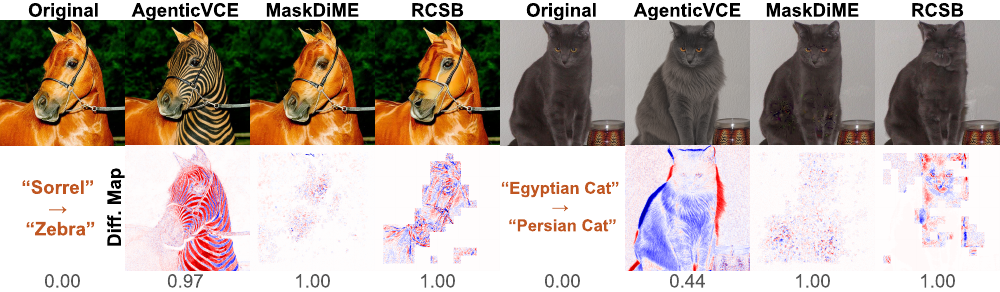}
  \caption{\textbf{Qualitative comparison on ImageNet.}
  Counterfactual images and difference maps compare AgenticVCE with MaskDiME and RCSB.
  Results for MaskDiME and RCSB are generated using their respective official GitHub repositories.
  In these examples, AgenticVCE introduces recognizable semantic changes, including zebra stripes and denser fur, while the baseline edits have less apparent semantic meaning.
  This comparison highlights AgenticVCE's advantage in generating semantically meaningful counterfactual edits.}
  \label{fig:qual_com_inet}
\end{figure*}

\begin{figure*}[!t]
  \centering
  \includegraphics[width=\linewidth]{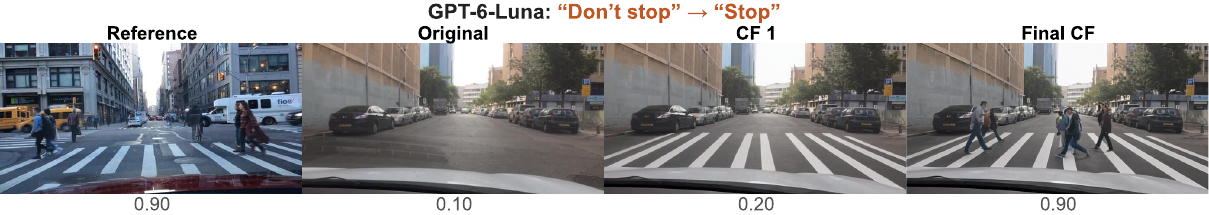}
  \caption{\textbf{Qualitative results on BDD100K.}
  AgenticVCE explains the proprietary GPT-6-Luna classifier using prediction scores returned through its API.
  Adding a marked crosswalk increases the ``stop'' score from 0.10 to 0.20. Subsequently adding pedestrians raises it to 0.90 and flips the decision to ``stop.''
  The sequence distinguishes the classifier's response to road markings alone from its response when pedestrians are present, providing stepwise evidence of local decision behavior without access to model internals.
  The leftmost image is a target-class reference. Numbers indicate ``stop'' scores.}
  \label{fig:qual_com_bdd}
\end{figure*}

\begin{table}[!t]
  \centering
  \caption{\textbf{Quantitative results on BDD100K.} Baseline results are reproduced from Table~2 of MaskDiME~\cite{Guo_2026_CVPR}. Best results are shown in \textbf{bold}. $^{\dagger}$ denotes results originally reported by ACE~\cite{jeanneret2023adversarial}. A dash denotes an unreported value.}
  \label{tab:bdd_comparison}
  \begingroup
  \setlength{\tabcolsep}{4pt}
  \renewcommand{\arraystretch}{1.08}
  \resizebox{\linewidth}{!}{%
    \begin{tabular}{@{}lc*{5}{r}@{}}
      \toprule
      Method & Black-Box & FR(\%)$\uparrow$ & FID$\downarrow$ & sFID$\downarrow$ & $S^3\uparrow$ & COUT$\uparrow$ \\
      \midrule
      STEEX~\cite{jacob2022steex} & $\times$ & 99.5 & 58.80 & -- & -- & -- \\
      DiME$^{\dagger}$~\cite{jeanneret2022diffusion} & $\times$ & 90.5 & 7.94 & 11.40 & 0.95 & 0.24 \\
      ACE $\ell_1$~\cite{jeanneret2023adversarial} & $\times$ & 99.9 & \textbf{1.02} & \textbf{6.25} & \textbf{1.0} & 0.75 \\
      ACE $\ell_2$~\cite{jeanneret2023adversarial} & $\times$ & 99.9 & 1.56 & 6.53 & \textbf{1.0} & 0.79 \\
      TiME~\cite{jeanneret2024text} & $\checkmark$ & 81.8 & 51.5 & 76.18 & 0.77 & 0.15 \\
      MaskDiME~\cite{Guo_2026_CVPR} & $\times$ & \textbf{100.0} & 3.19 & 7.85 & 0.99 & \textbf{0.85} \\
      \midrule
      AgenticVCE (Ours) & $\checkmark$ & 85.20 & 38.68 & 55.0 & 0.81 & 0.13 \\
      \bottomrule
    \end{tabular}%
  }
  \endgroup
\end{table}

\begin{figure}[!t]
  \centering
  \includegraphics[width=\linewidth]{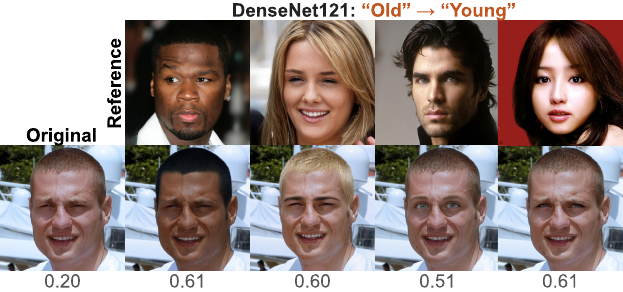}
  \caption{\textbf{Counterfactual diversity across reference images.}
  For the same original input and target class, AgenticVCE generates diverse semantic edits using different reference images (top), producing counterfactuals with distinct hair and facial appearances (bottom).
  Numbers indicate DenseNet121's prediction scores for ``young.''}
  \label{fig:ref_influence}
\end{figure}

\begin{figure}[t]
  \centering
  \includegraphics[width=\linewidth]{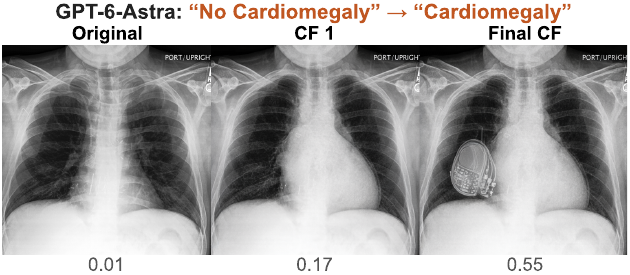}
  \caption{\textbf{Model debugging on CheXpert.}
  GPT-6-Astra's cardiomegaly score rises from 0.01 to 0.17 after enlarging the cardiac silhouette, then to 0.55 after adding an implanted cardiac device.}
  \label{fig:app_case1}
\end{figure}

\endgroup

\noindent\textbf{Qualitative Analysis.}
Figures~\ref{fig:scheme}, \ref{fig:qual_res_inet}, and~\ref{fig:qual_com_bdd} illustrate how AgenticVCE constructs counterfactuals through successive semantic interventions.
In Figure~\ref{fig:scheme}, DenseNet121 initially classifies the BDD100K image as ``forward.''
In the second round, AgenticVCE adds a vehicle at the center of the driving view. In the sixth round, it switches on the vehicle's taillights.
Both interventions increase the prediction score for ``slow down,'' while the edited images satisfy the prescribed similarity constraint relative to the original input, as measured by SSIM.
Their cumulative effect ultimately changes the classifier's decision to ``slow down.''

Figure~\ref{fig:qual_res_inet} further illustrates the explanatory value of this sequential formulation.
In the Cougar-to-Cheetah example, both the subject's appearance and the background change between the original image and the final counterfactual.
Comparing these two images alone cannot establish whether the background change influences the classifier's decision or is merely incidental.
By decomposing this transformation into verified semantic interventions and examining the corresponding classifier-score changes, AgenticVCE provides finer-grained evidence of how individual interventions affect the classifier's local decision behavior.

Figure~\ref{fig:qual_com_bdd} further demonstrates AgenticVCE with the MLLM-based classifier GPT-6-Luna on BDD100K.
Adding a marked crosswalk increases the ``stop'' score from 0.10 to 0.20, and subsequently placing pedestrians on the crosswalk raises it to 0.90.
The sequence distinguishes the modest response to the crosswalk alone from the larger response after pedestrians are introduced, providing an interpretable account of how the successive interventions change the classifier's output.
This example demonstrates that AgenticVCE can explain proprietary black-box classifiers accessed through APIs, without access to their architectures, parameters, or gradients.

\noindent\textbf{Method Comparison.}
Tables~\ref{tab:imagenet_comparison} and~\ref{tab:bdd_comparison} compare AgenticVCE with existing VCE approaches.
On BDD100K, AgenticVCE outperforms the black-box baseline TiME on FR, FID, sFID, and $S^3$.
Whereas TiME learns task-specific textual embeddings using the target classifier's training images, AgenticVCE requires neither access to the classifier's training set nor task-specific training.
Nevertheless, advanced gradient-based white-box methods, such as RCSB and MaskDiME, generally achieve stronger quantitative results.
Understanding this gap requires considering what the existing metrics capture: they measure prediction success, distributional realism, representation similarity, and classifier responses to pixel-level changes, but do not directly assess the semantic interpretability of the interventions.

Gradient-based methods optimize classifier responses in pixel or generative latent spaces, where improving the target score does not by itself ensure a semantically interpretable change.
Such optimization can exploit classifier-sensitive perturbations that have limited perceptual significance.
Figure~\ref{fig:qual_com_inet} illustrates this concern: in the sorrel-to-zebra example, the baseline outputs largely preserve the horse's visible appearance, whereas AgenticVCE introduces a recognizable stripe pattern.
This comparison illustrates a distinction between changing a prediction and making the responsible visual intervention understandable.

AgenticVCE specifies interventions in natural language, realizes them through instruction-guided diffusion editing, and verifies their semantic implementation.
This design explicitly constrains the search toward interpretable visual changes.
Such changes can involve larger appearance differences and consequently lower similarity scores.
Although the quantitative gaps remain relevant, these results should be interpreted alongside qualitative evidence to obtain a more complete assessment of VCE quality.

\noindent\textbf{Diversity Assessment.}
Figure~\ref{fig:ref_influence} shows that different reference images yield diverse counterfactual edits for the same input and target class.



\subsection{Application Case}
\label{sec:application_cases}

\noindent\textbf{Model Debugging.}
Figure~\ref{fig:app_case1} illustrates how AgenticVCE investigates the local decision behavior of the proprietary GPT-6-Astra-based image classifier on CheXpert.
The original chest radiograph is classified as ``no cardiomegaly,'' with a cardiomegaly score of 0.01.
Enlarging the cardiac silhouette increases this score to 0.17, while subsequently adding an implanted cardiac device raises it to 0.55 and changes the predicted class to ``cardiomegaly.''
The larger increase following device insertion suggests sensitivity to a device-related visual cue in addition to cardiac appearance, flagging a potential shortcut for further investigation.
An original--final comparison alone would combine these changes and obscure their respective contributions along the editing path.
By separating the interventions and recording the corresponding classifier responses, AgenticVCE exposes this distinction without access to model internals.
This case demonstrates the potential of AgenticVCE for assessing the trustworthiness of proprietary MLLMs in high-stakes visual decision-making tasks.

%
%
%
%




\section{Limitations \& Future Work}
\label{sec:limitations}

Although AgenticVCE supports black-box explanation, it requires prediction scores and does not directly support classifiers that return only class decisions.
Future work will extend the framework to decision-based black-box settings.

\section{Conclusion}
\label{sec:conclusion}

We presented AgenticVCE, a training-free multi-agent framework for generating sequential VCEs to explain black-box classification systems.
By decomposing VCE generation into a sequence of verified semantic interventions, AgenticVCE links individual visual changes to observed classifier responses, providing fine-grained local evidence for decision attribution.
The medical-imaging application case involving GPT-6-Astra demonstrates the potential of AgenticVCE to support the development of more trustworthy AI systems.

\clearpage
\section*{LLM Usage Statement}

Generative AI tools were used to assist with language translation, editing and polishing, literature search and discovery, and code editing and organization. All AI-assisted outputs were reviewed and verified by the authors.

\fi

\ifshowmainpaper\else
\makeatletter
\@namedef{r@sec:agenticvce}{{3.2}{4}{}{}{}}
\@namedef{r@sec:experimental_setup}{{4.1}{5}{}{}{}}
\makeatother
\setcounter{figure}{7}
\setcounter{table}{2}
\setcounter{equation}{10}
\fi

\clearpage
\appendix
\renewcommand{\thepage}{S\arabic{page}}
\setcounter{page}{1}
\maketitlesupplementary

\setlength{\floatsep}{8pt plus 2pt minus 2pt}
\setlength{\dblfloatsep}{8pt plus 2pt minus 2pt}
\setlength{\textfloatsep}{8pt plus 2pt minus 2pt}
\setlength{\intextsep}{8pt plus 2pt minus 2pt}
\captionsetup{skip=4pt}
\makeatletter
\setlength{\@fptop}{0pt}
\setlength{\@dblfptop}{0pt}
\setlength{\@fpsep}{8pt}
\setlength{\@dblfpsep}{8pt}
\makeatother

\section*{Appendix Overview}
This supplementary material provides implementation details, additional experimental analyses, and an additional application case for AgenticVCE. The appendices are organized as follows.
\begin{itemize}
    \item Appendix~\ref{app:implementation_details} details the Controller workflow and pseudocode, and explains the prompt architectures of the Planner, Executor, and Verifier.
    \item Appendix~\ref{app:experiment_details} specifies the experimental settings, hyperparameters, metric computation, and construction of MLLM-based image classifiers.
    \item Appendix~\ref{app:more_results} reports additional qualitative and quantitative results, analyzes computational efficiency, and assesses applicability across CNN-, ViT-, and MLLM-based classifiers.
    \item Appendix~\ref{app:more_application_cases} demonstrates feedback recommendation through a room-cleanup example using a ConvNeXt classifier trained on HINDER-2025~\cite{sun2025classification}.
    \item Appendix~\ref{app:agent_prompt_diagrams} provides the system prompts and user-message templates for the three agents, together with the prompts for the MLLM-based CheXpert classifier.
\end{itemize}

\section{Implementation Details}
\label{app:implementation_details}

\subsection{Controller Workflow}
\label{app:controller_pseudocode}
Algorithm~\ref{alg:agenticvce_controller} describes the pseudocode of the AgenticVCE Controller, using the notation of Section~\ref{sec:agenticvce}.
We denote the maximum number of rounds by $T_{\max}$, the maximum number of execution attempts per round by $K$, and the terminal target-class score threshold by $\tau$.
The sequence $\mathcal{S}$ contains the original image and subsequently accepted image states.
Each run uses a fixed dissimilarity budget $\delta$. Restarting with a larger budget follows the experimental protocol described in Section~\ref{sec:experimental_setup}.

\begin{algorithm*}[!t]
\small
\DontPrintSemicolon
\SetAlgoNoEnd
\SetAlgoNlRelativeSize{-1}
\SetCommentSty{textit}
\SetKwInput{KwIn}{Input}
\SetKwInput{KwOut}{Output}
\caption{AgenticVCE Controller for sequential VCE generation.}
\label{alg:agenticvce_controller}
\KwIn{Original image $\mathbf{x}_0$, reference image $\mathbf{x}_{\mathrm{ref}}$, score-based classifier $f$, round budget $T_{\max}$, execution budget $K$, dissimilarity budget $\delta$, minimum target-score gain $\epsilon$, and success threshold $\tau$.}
\KwOut{Sequence $\mathcal{S}$ of all accepted image states.}
Initialize $f$ for the task if required, then query $f(\mathbf{x}_0)$ and $f(\mathbf{x}_{\mathrm{ref}})$\;
$y_{\mathrm{src}}\gets\hat y(\mathbf{x}_0)$, $y_{\mathrm{tgt}}\gets\hat y(\mathbf{x}_{\mathrm{ref}})$\;
$h_0\gets(o_0)$ with the initial images and anonymized source/target scores, $\mathcal{S}\gets(\mathbf{x}_0)$\;
\If{$y_{\mathrm{src}}=y_{\mathrm{tgt}}$}{
    \KwRet $\mathcal{S}$ \tcp*{No editing is required}
}
\For{$t\gets1$ \KwTo $T_{\max}$}{
    Obtain a valid $a_t\sim\pi_\theta(\,\cdot\mid\mathbf{x}_{t-1},\mathbf{x}_{\mathrm{ref}},h_{t-1})$ using bounded response and contract validation\;
    $z_t^{(0)}\gets\varnothing$\;
    \For{$k\gets1$ \KwTo $K$}{
        $\tilde{\mathbf{x}}_t^{(k)}\sim\mathcal{T}_\theta(\,\cdot\mid\mathbf{x}_{t-1},a_t,\mathbf{x}_{\mathrm{ref}},z_t^{(k-1)})$ \tcp*{Executor generates $u_t$ and edits the base}
        $q_t^{(k)}\gets1$\;
        \ForEach{$\ell\in(\mathrm{loc},\mathrm{coh},\mathrm{ful})$ in this order}{
            $q_{t,\ell}^{(k)}\gets\operatorname{Verifier}_{\ell}(\mathbf{x}_{t-1},\tilde{\mathbf{x}}_t^{(k)},a_t,\mathbf{x}_{\mathrm{ref}})$ \tcp*{Independent check without score feedback}
            \If{$q_{t,\ell}^{(k)}=0$}{
                $q_t^{(k)}\gets0$\;
                $z_t^{(k)}\gets(\tilde{\mathbf{x}}_t^{(k)},\text{Verifier evidence and repair suggestions})$\;
                \textbf{break} \tcp*{Stop at the first failed check}
            }
        }
        \If{$q_t^{(k)}=1$}{\textbf{break} \tcp*{Verification succeeded}}
    }
    $\tilde{\mathbf{x}}_t\gets\tilde{\mathbf{x}}_t^{(k)}$, $q_t\gets q_t^{(k)}$\;
    Query $f(\tilde{\mathbf{x}}_t)$ and measure $d(\mathbf{x}_0,\tilde{\mathbf{x}}_t)=1-\operatorname{SSIM}(\mathbf{x}_0,\tilde{\mathbf{x}}_t)$\;
    $\Delta_t\gets f_{y_{\mathrm{tgt}}}(\tilde{\mathbf{x}}_t)-f_{y_{\mathrm{tgt}}}(\mathbf{x}_{t-1})$\;
    $b_t\gets\mathbf{1}[q_t=1]\,\mathbf{1}[\Delta_t>\epsilon]\,\mathbf{1}[d(\mathbf{x}_0,\tilde{\mathbf{x}}_t)\le\delta]$\;
    \eIf{$b_t=1$}{
        $\mathbf{x}_t\gets\tilde{\mathbf{x}}_t$, append $\mathbf{x}_t$ to $\mathcal{S}$\;
    }{
        $\mathbf{x}_t\gets\mathbf{x}_{t-1}$ \tcp*{Keep the accepted state}
    }
    $o_t\gets$ record of the candidate, execution and verification trace, anonymized source/target score feedback, dissimilarity, and acceptance decision\;
    $h_t\gets(h_{t-1},a_t,o_t)$ \tcp*{Accepted and rejected experiments inform later planning}
    \If{$b_t=1$ \textbf{and} $\hat y(\mathbf{x}_t)=y_{\mathrm{tgt}}$ \textbf{and} $f_{y_{\mathrm{tgt}}}(\mathbf{x}_t)\ge\tau$}{
        \KwRet $\mathcal{S}$\;
    }
}
\KwRet $\mathcal{S}$\;
\end{algorithm*}

All execution attempts within a round share the same base $\mathbf{x}_{t-1}$ and action specification $a_t$.
The Controller queries the classifier only on the candidate from the final execution attempt. If verification still fails after $K$ attempts, its scores are recorded for diagnostics, but the candidate remains rejected.
Previously measured classifier scores are cached, so computing $\Delta_t$ does not require querying the base image again.

The Controller retains complete classifier predictions internally for bookkeeping and termination checks.
When constructing the experimental history and feedback supplied to the Planner, it exposes only the source- and target-class scores, $f_{y_{\mathrm{src}}}(\mathbf{x})$ and $f_{y_{\mathrm{tgt}}}(\mathbf{x})$, under the anonymous aliases \texttt{Source\_Class} and \texttt{Target\_Class}.
The original class names and the scores of all other classes are withheld from the Planner.
This restriction reduces label-driven shortcut planning and encourages intervention design grounded in visual evidence and observed classifier responses.

\subsection{Agents}
\label{app:agent_prompts}
The three agents share an MLLM service but use role-specific system messages and runtime user requests.
System prompts combine a role definition, workflow rules, and an injected output-format guide.
The generated JSON responses are parsed and validated locally.
The corresponding prompts are provided in Appendix~\ref{app:agent_prompt_diagrams}, with blue, orange, and green borders identifying the Planner, Executor, and Verifier, respectively.


\subsubsection{Planner}
\label{app:planner_prompts}
The Planner's system message specifies the scientific reasoning procedure and the planning contract.
An output-format guide and a JSON example are inserted into the system template, defining the five fields \texttt{observation}, \texttt{induction}, \texttt{hypothesis}, \texttt{deductive\_prediction}, and \texttt{experiment\_design}, i.e., the experiment specification passed to the Executor.
The Controller constructs a new multimodal user message each round from the original image, reference image, current accepted base, and the structured record of completed experiments.
Historical experiments are represented by textual records with explicit base-round identities, scores, validity assessments, and outcomes.
The request also includes the current thresholds and a summary of measured responses.
Outcome-specific guidance helps the Planner interpret the latest experiment, and planning-contract violations trigger a correction message requesting a complete revised proposal.
The corresponding prompts are provided in Appendix~\ref{app:planner_prompt_diagrams}.

\subsubsection{Executor}
\label{app:executor_prompts}
The Executor combines a fixed system message and output-format guide with separate user templates for initial execution and execution repair.
Its response contains a single \texttt{instruction} field, which the Controller passes to the image-editing tool.
Both requests provide the fixed experiment design, current base image, and reference image.
A repair request additionally includes the previous instruction, the failed candidate, the Verifier audit, and earlier execution-attempt summaries.
The base and design remain unchanged throughout repair.
The Executor uses Qwen-Image-2.1 as its image-editing tool, supplying the current base image, reference image, and generated editing instruction for each editing request.
The system prompt and the execution and repair templates are provided in Appendix~\ref{app:executor_prompt_diagrams}.

\subsubsection{Verifier}
\label{app:verifier_prompts}
The Verifier uses one shared system message and output-format guide, together with three check-specific user templates for edit locality, variable coherence, and target fulfillment.
Each check is performed in a separate MLLM call containing the experiment design together with images of the exact editing base, the candidate, and the reference.
The response reports \texttt{evidence}, a Boolean \texttt{passed} decision, and an \texttt{execution\_suggestion} for a failed check.
The Controller checks edit locality, variable coherence, and target fulfillment in that order and stops at the first failure.
The resulting evidence and suggestion are supplied to the Executor for repair under the same design.
The corresponding prompts are provided in Appendix~\ref{app:verifier_prompt_diagrams}.

\section{Experiment Details}
\label{app:experiment_details}

\subsection{Experimental Settings}
\label{app:experimental_settings}
\noindent\textbf{Benchmark subsets.}
Following MaskDiME~\cite{Guo_2026_CVPR}, we use the CelebA-HQ~\cite{karras2017progressive} test split containing 2,824 images and the ImageNet~\cite{deng2009imagenet} subset containing 7,800 images from the Sorrel--Zebra, Persian Cat--Egyptian Cat, and Cougar--Cheetah category pairs.
Both transition directions are evaluated for each ImageNet pair.
For BDD100K~\cite{yu2020bdd100k}, we randomly select 2,048 images out of the 10,000-image validation split for the binary driving-decision task, Forward versus Slow Down.

\noindent\textbf{Reference-image selection.}
For each original image and desired target class, a reference image is sampled at random from the same dataset among images predicted as that target class by the target classifier.
Thus, reference eligibility is determined by the classifier's prediction rather than the dataset annotation.
The reference provides visual evidence about the target class and remains fixed throughout the generation process for that input.

\noindent\textbf{Image preprocessing.}
All images are converted to RGB.
For CelebA-HQ and ImageNet, original and reference images are prepared at $512\times512$ for agent observation and image editing, and this working resolution is maintained throughout the editing process.
Before querying the target classifier or computing evaluation metrics, copies of the original and edited images are resized to $256\times256$, matching the benchmark resolution used by MaskDiME.
For BDD100K, images remain at $512\times256$ for agent observation, image editing, classifier queries, and metric evaluation.
All dimensions are specified as width $\times$ height.
The feature extractors used for evaluation subsequently apply their metric-specific preprocessing, as detailed in Appendix~\ref{app:metric_computation}.

\noindent\textbf{Inference and editing services.}
Both DeepSeek-V4.1-Flash-1017~\cite{xu2026deepseek} and Qwen-Image-2.1~\cite{teamqwen} are open-weight models that support local deployment.
For batch experiments, all three agents share a cloud-based MLLM inference service provided by Alibaba Cloud.
The image editing service runs on a local GPU and is invoked by the Executor.

\subsection{Hyperparameters}
\label{app:hyperparameters}
Table~\ref{tab:agenticvce_hyperparameters} summarizes the Controller and generation settings.

\par\medskip
\noindent\begin{minipage}{\linewidth}
\captionof{table}{\textbf{Hyperparameter settings for experiments.}}
\label{tab:agenticvce_hyperparameters}
\centering
\small
\setlength{\tabcolsep}{3pt}
\renewcommand{\arraystretch}{1.04}
\begin{tabular}{@{}p{0.70\linewidth}p{0.25\linewidth}@{}}
\toprule
\textbf{Hyperparameter} & \textbf{Value} \\
\midrule
\multicolumn{2}{@{}l}{\textit{Controller}} \\
Maximum rounds per run $T_{\max}$ & $30$ \\
Execution attempts per round $K$ & $3$ \\
Dissimilarity budget $\delta$ & $0.5,\,0.6,\,0.7$ \\
Minimum target-score gain $\epsilon$ & $0.01$ \\
Terminal target-score threshold $\tau$ & $0$ \\
\midrule
\multicolumn{2}{@{}l}{\textit{MLLM inference (DeepSeek-V4.1-Flash-1017)}} \\
Planner temperature & $0.2$ \\
Executor temperature & $0.2$ \\
Verifier temperature & $0.1$ \\
Response-validation attempt limit & $10$ \\
Thinking mode & Disabled \\
\midrule
\multicolumn{2}{@{}l}{\textit{Image editing (Qwen-Image-2.1)}} \\
Diffusion inference steps & $40$ \\
Classifier-free guidance scale & $1.0$ \\
Base random seed & $42$ \\
Negative prompt & None \\
\bottomrule
\end{tabular}
\end{minipage}
\par\medskip

The dissimilarity budgets follow the restart protocol in Section~\ref{sec:experimental_setup}.
Since $d=1-\operatorname{SSIM}$, these budgets correspond to SSIM lower bounds of $0.5$, $0.4$, and $0.3$, respectively.
The execution budget $K$ includes the initial attempt, allowing at most two repairs per round.
Successful termination primarily requires the target class to have the highest prediction score.
An additional minimum target-class score threshold $\tau$ can be imposed.
In our experiments, we set $\tau=0$, so only a prediction flip to the target class is required for successful termination.

\subsection{Metric Computation}
\label{app:metric_computation}
We follow the evaluation protocol of MaskDiME~\cite{Guo_2026_CVPR} and its referenced ACE implementation~\cite{jeanneret2023adversarial} for FR, FID, sFID, $S^3$, COUT, FVA, FS, MNAC, and CD.
SSIM is additionally used to enforce our image-similarity constraint.
Let $N$ denote the number of evaluated inputs, $\mathbf{x}_{0,i}$ the original image, $\mathbf{x}'_i$ the final output, and $y_{\mathrm{src},i}$ and $y_{\mathrm{tgt},i}$ the source and desired target classes for input $i$.
Only the final output for each input is evaluated, rather than all intermediate images in its sequential VCE.

\noindent\textbf{Structural Similarity (SSIM).}
SSIM~\cite{wang2004image} compares local luminance, contrast, and structure.
For each spatial position $p$ and RGB channel $c$, the local similarity between images $\mathbf{x}$ and $\mathbf{z}$ is
\begin{equation}
s_{p,c}(\mathbf{x},\mathbf{z})=
\frac{(2\mu_x\mu_z+C_1)(2\sigma_{xz}+C_2)}
{(\mu_x^2+\mu_z^2+C_1)(\sigma_x^2+\sigma_z^2+C_2)},
\label{eq:app_ssim_local}
\end{equation}
where the means, variances, and covariance are computed within an $11\times11$ Gaussian window with standard deviation $1.5$ centered at $p$ in channel $c$.
We use $C_1=(0.01L)^2$ and $C_2=(0.03L)^2$, with intensity range $L=255$.
Our implementation averages the local scores over spatial positions and channels as
\begin{equation}
\operatorname{SSIM}(\mathbf{x},\mathbf{z})=
\frac{1}{3HW}\sum_{p=1}^{HW}\sum_{c=1}^{3}s_{p,c}(\mathbf{x},\mathbf{z}).
\label{eq:app_ssim}
\end{equation}
If needed, the candidate is resized to the original image resolution using Lanczos resampling before comparison.
The Controller evaluates each candidate relative to $\mathbf{x}_0$, using $d=1-\operatorname{SSIM}$ and accepting only candidates with $d\le\delta$ that also satisfy the verification and score-gain requirements.

\noindent\textbf{Flip Rate (FR).}
FR measures the percentage of inputs whose final output is classified as the desired target class and is computed as
\begin{equation}
\operatorname{FR}=\frac{100}{N}\sum_{i=1}^{N}
\mathbf{1}\!\left[\hat y(\mathbf{x}'_i)=y_{\mathrm{tgt},i}\right].
\label{eq:app_fr}
\end{equation}
Unsuccessful attempts remain in the denominator.
For multiclass tasks, a change to a class other than the specified target is not counted as a successful flip.

\noindent\textbf{Fr\'echet Inception Distance (FID).}
Following MaskDiME's evaluation script, FID~\cite{heusel2017gans} compares the real input set $\mathcal{R}=\{\mathbf{x}_{0,i}\}_{i=1}^{N}$ with the set $\mathcal{G}$ of final outputs that successfully reach their target classes.
Images are encoded using the 2,048-dimensional pool-3 features of the FID Inception-v3 network, with the preprocessing provided by \texttt{pytorch\_fid}, including internal resizing to $299\times299$.
Let $(\boldsymbol{\mu}_{R},\Sigma_R)$ and $(\boldsymbol{\mu}_{G},\Sigma_G)$ denote the empirical feature means and covariances of these sets.
Then
\begin{equation}
\begin{aligned}
\operatorname{FID}(\mathcal{R},\mathcal{G})
={}&\|\boldsymbol{\mu}_{R}-\boldsymbol{\mu}_{G}\|_2^2\\
&+\operatorname{tr}\!\left(\Sigma_R+\Sigma_G
-2(\Sigma_R\Sigma_G)^{1/2}\right).
\end{aligned}
\label{eq:app_fid}
\end{equation}
Thus, unsuccessful outputs affect FR but are excluded from the generated-image distribution used for FID.

\noindent\textbf{Split-FID (sFID).}
Here, sFID denotes the split-FID introduced by ACE~\cite{jeanneret2023adversarial} and adopted by MaskDiME.
It reduces the bias caused by comparing counterfactuals with the same originals whose pixels they largely preserve.
For each comparison $r$, the original-image indices are randomly partitioned into two disjoint halves $A_r$ and $B_r$.
Let $\mathcal{R}_{A_r}$ contain the originals indexed by $A_r$, and $\mathcal{G}_{B_r}$ the successful outputs originating from $B_r$.
The reported score is the average of ten such cross-split FID estimates, computed as
\begin{equation}
\operatorname{sFID}=\frac{1}{R}\sum_{r=1}^{R}
\operatorname{FID}(\mathcal{R}_{A_r},\mathcal{G}_{B_r}),
\qquad R=10.
\label{eq:app_sfid}
\end{equation}
Splitting is performed by original-image identity, so an output and its own original never appear on opposite sides of the same FID comparison.
The feature extractor and Gaussian-distance computation are identical to those used for FID.

\noindent\textbf{SimSiam Similarity ($S^3$).}
Following the reference evaluation script, let $\mathcal{I}$ index the initially correctly classified inputs, including both successful and unsuccessful counterfactual attempts, and let $M=|\mathcal{I}|$.
The metric measures the mean cosine similarity between original and output representations~\cite{jeanneret2023adversarial}, computed as
\begin{equation}
S^3=\frac{1}{M}\sum_{i\in\mathcal{I}}
\frac{\psi(\mathbf{x}_{0,i})^{\mathsf T}\psi(\mathbf{x}'_i)}
{\|\psi(\mathbf{x}_{0,i})\|_2\,\|\psi(\mathbf{x}'_i)\|_2}.
\label{eq:app_s3}
\end{equation}
Here, $\psi$ is the pretrained SimSiam ResNet-50 encoder including its projection head, as used in ACE's implementation.
RGB inputs are scaled to $[0,1]$ and normalized using channel means $(0.485,0.456,0.406)$ and standard deviations $(0.229,0.224,0.225)$.
The predictor head is not used.

\noindent\textbf{Counterfactual Transition (COUT).}
COUT~\cite{khorram2022cycle} measures the difference between the target- and source-class areas under pixel-replacement curves.
We use the same input--output pairs $\mathcal{I}$ as for $S^3$ and the RGB evaluation procedure referenced by MaskDiME.
For each pair, the spatial difference map is
\begin{equation}
a_i(p)=\sum_{c=1}^{3}
\left|x'_{i,p,c}-x_{0,i,p,c}\right|.
\label{eq:app_cout_difference}
\end{equation}
The map is min--max normalized and its $P=HW$ positions are sorted in descending order.
Starting from the original, each step replaces the next batch of pixels with their counterfactual values in all three channels.
With $b=\max(1,\lfloor P/50\rfloor)$ and $J=\lceil P/b\rceil$, let $\mathbf{m}_i^{(j)}$ select the first $\min(jb,P)$ positions in this ordering.
The intermediate image is
\begin{equation}
\mathbf{z}_i^{(j)}=
\mathbf{m}_i^{(j)}\odot\mathbf{x}'_i+
(1-\mathbf{m}_i^{(j)})\odot\mathbf{x}_{0,i},
\label{eq:app_cout_image}
\end{equation}
where $j\in\{0,\ldots,J\}$, $\mathbf{z}_i^{(0)}=\mathbf{x}_{0,i}$, and $\mathbf{z}_i^{(J)}=\mathbf{x}'_i$.
Define the score difference at each step as
\begin{equation}
g_i^{(j)}=
f_{y_{\mathrm{tgt},i}}(\mathbf{z}_i^{(j)})-
f_{y_{\mathrm{src},i}}(\mathbf{z}_i^{(j)}).
\label{eq:app_cout_response}
\end{equation}
Using the reference implementation's trapezoidal rule and pixel-batch normalization gives
\begin{equation}
\operatorname{COUT}=\frac{b}{MP}\sum_{i\in\mathcal{I}}
\left[\frac{g_i^{(0)}}{2}+\sum_{j=1}^{J-1}g_i^{(j)}
+\frac{g_i^{(J)}}{2}\right].
\label{eq:app_cout}
\end{equation}
For multiclass classifiers, the source and target scores are taken from the full softmax output without renormalizing the selected pair.
For binary classifiers, the two scores are complementary probabilities obtained from the binary logit.
These curves are constructed from the original and final images for evaluation and are distinct from AgenticVCE's semantic intervention sequence.

\noindent\textbf{Face Verification Accuracy (FVA).}
For the facial-image evaluation in Table~\ref{tab:celeba_hq_comparison}, let $\mathcal{V}$ index successful counterfactual outputs and $n_V=|\mathcal{V}|$.
Following the reference script, FVA uses a ResNet-50 face-recognition model pretrained on VGGFace2.
Inputs are resized to $224\times224$, converted from RGB to BGR, and centered using the channel means $(91.4953,103.8827,131.0912)$.
Let $\varphi$ denote its feature extractor and define the cosine similarity of each original--counterfactual pair as
\begin{equation}
s_i=\frac{\varphi(\mathbf{x}_{0,i})^{\mathsf T}\varphi(\mathbf{x}'_i)}
{\|\varphi(\mathbf{x}_{0,i})\|_2\,\|\varphi(\mathbf{x}'_i)\|_2}.
\label{eq:app_face_similarity}
\end{equation}
A pair is verified as retaining the same identity when $s_i>0.5$.
The percentage of verified pairs is
\begin{equation}
\operatorname{FVA}=\frac{100}{n_V}\sum_{i\in\mathcal{V}}
\mathbf{1}[s_i>0.5].
\label{eq:app_fva}
\end{equation}

\noindent\textbf{Face Similarity (FS).}
FS~\cite{jeanneret2023adversarial} uses the same face encoder and evaluation pairs as FVA, reporting the mean cosine similarity without thresholding as
\begin{equation}
\operatorname{FS}=\frac{1}{n_V}\sum_{i\in\mathcal{V}}s_i.
\label{eq:app_fs}
\end{equation}
It provides a continuous measure of identity preservation.

\noindent\textbf{Mean Number of Attributes Changed (MNAC).}
MNAC~\cite{rodriguez2021beyond} measures attribute-level sparsity using a pretrained attribute oracle that is separate from the target classifier.
For the $A=40$ facial attributes, let $O_j(\mathbf{x})$ be the oracle score for attribute $j$ and let $\hat a_j(\mathbf{x})=\mathbf{1}[O_j(\mathbf{x})>0.5]$.
We count the binary attribute predictions that differ between each successful output and its original, including the queried attribute, and average this count over successful outputs as
\begin{equation}
\operatorname{MNAC}=\frac{1}{n_V}\sum_{i\in\mathcal{V}}\sum_{j=1}^{A}
\mathbf{1}\!\left[\hat a_j(\mathbf{x}'_i)\ne\hat a_j(\mathbf{x}_{0,i})\right].
\label{eq:app_mnac}
\end{equation}

\noindent\textbf{Correlation Difference (CD).}
CD~\cite{jeanneret2022diffusion} assesses whether co-occurring attribute changes follow correlations in the training data.
Using the same oracle predictions as MNAC, define the signed change in attribute $j$ for pair $i$ as
\begin{equation}
\Delta a_{i,j}=\hat a_j(\mathbf{x}'_i)-\hat a_j(\mathbf{x}_{0,i}).
\label{eq:app_cd_change}
\end{equation}
For the queried attribute $q$, we compute Pearson correlations between its changes and those of each attribute $j$ over the successful pairs as
\begin{equation}
\rho^{\mathrm{edit}}_{j,q}=\operatorname{corr}_{i\in\mathcal{V}}
\bigl(\Delta a_{i,j},\Delta a_{i,q}\bigr).
\label{eq:app_cd_edit_correlation}
\end{equation}
Let $\rho^{\mathrm{data}}_{j,q}=\operatorname{corr}(a_j,a_q)$ denote the corresponding correlation computed from binary ground-truth training annotations.
Following the reference implementation, CD sums the absolute differences across all attributes as
\begin{equation}
\operatorname{CD}=\sum_{j=1}^{A}
\left|\rho^{\mathrm{edit}}_{j,q}-\rho^{\mathrm{data}}_{j,q}\right|.
\label{eq:app_cd}
\end{equation}
The sum is not divided by the number of attributes.

For bidirectional tasks, the two transition directions are pooled before computing FID and sFID.
FR is computed from the combined success and input counts, while $S^3$, COUT, FVA, FS, and MNAC are averaged over individual eligible pairs, weighting each direction by its sample count.
For CD, attribute-change correlations are computed jointly over the pooled successful pairs.

\subsection{Target Classifiers}
\label{app:classifier_prompts}

\noindent\textbf{Trained image classifiers.}
For CelebA-HQ, the DenseNet121 classifier released with STEEX~\cite{jacob2022steex} is trained only on the \texttt{Smiling}, \texttt{Young}, and \texttt{Male} labels.
We additionally train DenseNet121 on the \texttt{Eyeglasses}, \texttt{Wearing\_Hat}, and \texttt{Black\_Hair} labels of CelebA-HQ to extend its attribute coverage.
We also train a ConvNeXt-Small classifier on HINDER-2025~\cite{sun2025classification} to distinguish ``messy'' from ``clean'' room images for the feedback-recommendation case in Appendix~\ref{app:more_application_cases}.

\noindent\textbf{MLLM-based image classifiers.}
We use task-specific prompts to obtain independent, continuous visual-evidence scores in $[0,1]$ for a fixed label set and predict the highest-scoring class.
Scores need not sum to one, and each image is evaluated without the agents' experimental history.
ImageNet queries use the source and target classes identified from the original and reference images.
BDD100K queries score the classes of a selected attribute, while CheXpert queries score Positive, Negative, and Uncertain for a selected observation.
The GPT-based classifiers are accessed through OpenAI's official API.
An example pair of system and user prompts for the CheXpert classifier is provided in Appendix~\ref{app:classifier_prompt_panels}.

\section{More Results \& Analysis}
\label{app:more_results}
\subsection{Results on CelebA-HQ}
\label{app:celebahq_results}
Figure~\ref{fig:qual_res_celeb} presents qualitative results for the no-smile-to-smile and old-to-young tasks using DenseNet121~\cite{huang2017densely} as the target classifier.
In the left group, the first row produces a recognizable smile, consistent with human understanding of the target attribute.
The second and third rows in this group, however, reveal unexpected classifier behavior. Removing facial hair increases the smile score from 0.29 to 0.58, whereas adding a beard increases it from 0.22 to 0.70.
These opposing interventions both flip the prediction from ``no smile'' to ``smile'' for their respective inputs.
Such context-dependent responses suggest a potential mismatch between the classifier's learned visual cues and the intended facial-expression concept.
By exposing these unexpected responses through explicit semantic interventions, AgenticVCE helps characterize the classifier's local decision behavior and identify potential failure modes for further investigation.

Table~\ref{tab:celeba_hq_comparison} shows that AgenticVCE obtains lower FID and higher FVA and FS than the black-box baseline TiME across all four tasks, while gradient-based white-box methods generally achieve stronger image-fidelity and attribute-sparsity scores.
Figure~\ref{fig:qual_com_celeb} complements this comparison by showing that AgenticVCE visibly removes eyeglasses and hats, whereas some baseline outputs retain these attributes despite high target-class scores.
This contrast illustrates that prediction changes and favorable quantitative scores do not necessarily establish semantically meaningful interventions.
AgenticVCE's natural-language-guided edits make the visual changes explicit, although such changes can involve larger appearance differences.
The quantitative gaps therefore remain relevant, but should be considered alongside the qualitative results when assessing VCE quality.

\begingroup
\makeatletter
\let\ftype@table\ftype@figure
\makeatother
\begin{figure*}[!t]
  \centering
  \includegraphics[width=\linewidth]{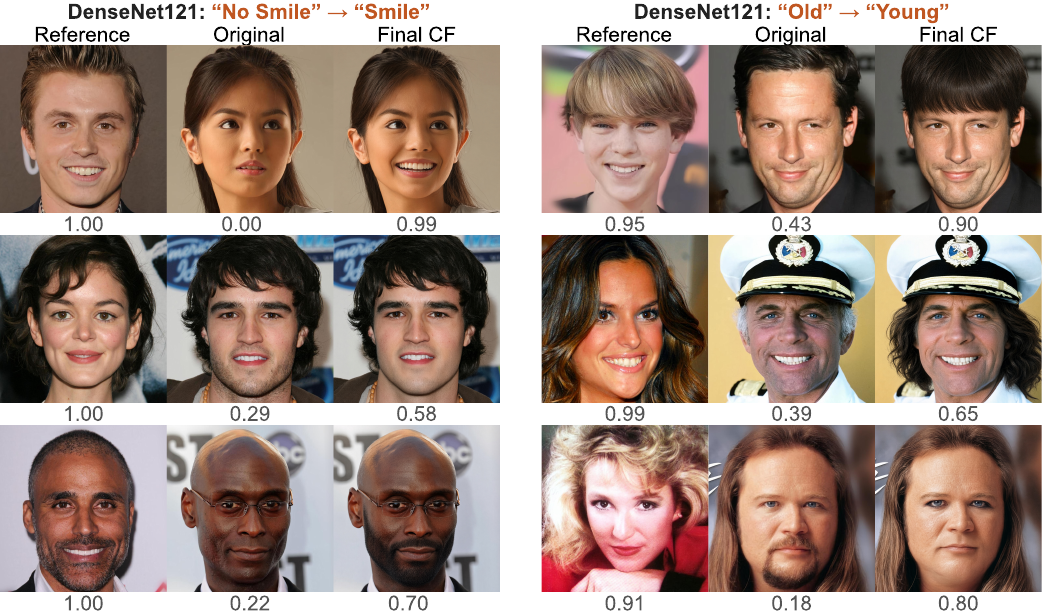}
  \caption{\textbf{Qualitative results on CelebA-HQ.}
  Three no-smile-to-smile examples (left) and three old-to-young examples (right) show target-class references, original inputs, and final counterfactuals (CFs).
  All final CFs flip the predictions of DenseNet121~\cite{huang2017densely} to the desired class.
  Beyond recognizable expression changes, the examples expose local classifier responses to changes in facial hair and hairstyle.
  Numbers indicate target-class prediction scores.}
  \label{fig:qual_res_celeb}
\end{figure*}

\begin{figure*}[!tp]
  \centering
  \begin{minipage}{\textwidth}
  \captionsetup{hypcap=false}
  \captionof{table}{\textbf{Quantitative results on CelebA-HQ} for the Smile, Age, Eyeglasses, and Wearing Hat tasks.
  Baseline results for Smile and Age are reproduced from Table~1 of MaskDiME~\cite{Guo_2026_CVPR}, using the DenseNet121 classifier released with STEEX~\cite{jacob2022steex}.
  For Eyeglasses and Wearing Hat, baseline counterfactuals are generated using each method's official GitHub implementation, with a DenseNet121 classifier that we retrain on the \texttt{black\_hair}, \texttt{eyeglasses}, and \texttt{wearing\_hat} labels of CelebA-HQ.
  Best displayed results are shown in \textbf{bold}.}
  \label{tab:celeba_hq_comparison}
  \begingroup
  \setlength{\tabcolsep}{3pt}
  \renewcommand{\arraystretch}{1.08}
  \resizebox{\textwidth}{!}{%
    \begin{tabular}{@{}lc*{16}{r}@{}}
      \toprule
      & & \multicolumn{8}{c}{Smile} & \multicolumn{8}{c}{Age} \\
      \cmidrule(lr){3-10}\cmidrule(lr){11-18}
      Method & Black-Box & FR(\%)$\uparrow$ & FID$\downarrow$ & sFID$\downarrow$ & FVA$\uparrow$ & FS$\uparrow$ & MNAC$\downarrow$ & CD$\downarrow$ & COUT$\uparrow$
             & FR(\%)$\uparrow$ & FID$\downarrow$ & sFID$\downarrow$ & FVA$\uparrow$ & FS$\uparrow$ & MNAC$\downarrow$ & CD$\downarrow$ & COUT$\uparrow$ \\
      \midrule
      DiME~\cite{jeanneret2022diffusion} & $\times$ & 97.0 & 18.10 & 27.7 & 96.7 & 0.67 & 2.63 & \textbf{1.82} & 0.65 & 97.0 & 18.7 & 27.8 & 95.0 & 0.66 & 2.10 & 4.29 & 0.56 \\
      ACE $\ell_1$~\cite{jeanneret2023adversarial} & $\times$ & 95.0 & 3.21 & 20.2 & \textbf{100.0} & 0.89 & 1.56 & 2.61 & 0.55 & 95.0 & 5.31 & 21.7 & 99.6 & 0.81 & 1.53 & 5.40 & 0.40 \\
      ACE $\ell_2$~\cite{jeanneret2023adversarial} & $\times$ & 95.0 & 6.93 & 22.0 & \textbf{100.0} & 0.84 & 1.87 & 2.21 & 0.60 & 95.0 & 16.40 & 28.2 & 99.6 & 0.77 & 1.92 & 4.21 & 0.53 \\
      TiME~\cite{jeanneret2024text} & $\checkmark$ & 97.1 & 10.98 & 23.8 & 96.6 & 0.79 & 2.97 & 2.32 & 0.63 & 89.9 & 20.9 & 32.9 & 79.3 & 0.63 & 4.19 & 4.29 & 0.31 \\
      RCSB~\cite{sobieski2024rethinking} & $\times$ & 98.9 & 3.04 & 20.0 & \textbf{100.0} & 0.93 & \textbf{1.22} & 3.22 & \textbf{0.83} & 99.4 & 4.92 & 27.3 & \textbf{100.0} & \textbf{0.96} & \textbf{1.47} & 5.16 & \textbf{0.80} \\
      MaskDiME~\cite{Guo_2026_CVPR} & $\times$ & \textbf{99.4} & \textbf{2.51} & \textbf{18.1} & \textbf{100.0} & \textbf{0.94} & 1.41 & 2.67 & 0.69 & \textbf{99.6} & \textbf{4.43} & \textbf{19.4} & \textbf{100.0} & 0.88 & 1.82 & 4.67 & 0.63 \\
      \midrule
      AgenticVCE (Ours) & $\checkmark$ & 97.99 & 7.95 & 25.8 & 97.6 & 0.85 & 4.03 & 3.16 & 0.52 & 82.91 & 20.81 & 43.9 & 89.6 & 0.74 & 4.69 & \textbf{3.52} & 0.01 \\
      \midrule
      \addlinespace[2pt]
      & & \multicolumn{8}{c}{Eyeglasses} & \multicolumn{8}{c}{Wearing Hat} \\
      \cmidrule(lr){3-10}\cmidrule(lr){11-18}
      Method & Black-Box & FR(\%)$\uparrow$ & FID$\downarrow$ & sFID$\downarrow$ & FVA$\uparrow$ & FS$\uparrow$ & MNAC$\downarrow$ & CD$\downarrow$ & COUT$\uparrow$
             & FR(\%)$\uparrow$ & FID$\downarrow$ & sFID$\downarrow$ & FVA$\uparrow$ & FS$\uparrow$ & MNAC$\downarrow$ & CD$\downarrow$ & COUT$\uparrow$ \\
      \midrule
      DiME~\cite{jeanneret2022diffusion} & $\times$ & 35.55 & 67.73 & 94.4 & 97.8 & 0.68 & 3.31 & 3.68 & -0.39 & 18.75 & 90.66 & 122.3 & 96.9 & 0.69 & 3.25 & 3.38 & -0.73 \\
      ACE $\ell_1$~\cite{jeanneret2023adversarial} & $\times$ & 64.06 & 16.54 & 49.2 & 99.8 & 0.85 & 1.48 & 3.14 & 0.02 & 52.64 & 25.32 & 56.6 & \textbf{100.0} & 0.87 & 1.51 & 2.60 & -0.18 \\
      ACE $\ell_2$~\cite{jeanneret2023adversarial} & $\times$ & 88.18 & 19.57 & 45.9 & 99.3 & 0.80 & 2.21 & 3.18 & 0.31 & \textbf{98.83} & 23.42 & 47.1 & \textbf{100.0} & 0.81 & 2.20 & \textbf{2.24} & 0.23 \\
      TiME~\cite{jeanneret2024text} & $\checkmark$ & 90.82 & 29.89 & 52.2 & 83.8 & 0.66 & 5.38 & 3.89 & 0.72 & 22.85 & 108.32 & 132.7 & 64.1 & 0.59 & 5.48 & 3.47 & -0.62 \\
      RCSB~\cite{sobieski2024rethinking} & $\times$ & \textbf{99.61} & 40.26 & 65.0 & 65.4 & 0.55 & 5.12 & \textbf{2.89} & 0.92 & 98.34 & 62.92 & 85.1 & 73.2 & 0.58 & 4.10 & 2.46 & \textbf{0.69} \\
      MaskDiME~\cite{Guo_2026_CVPR} & $\times$ & 96.68 & \textbf{7.53} & \textbf{38.0} & \textbf{100.0} & \textbf{0.92} & \textbf{1.42} & 3.45 & 0.74 & 71.19 & \textbf{14.29} & \textbf{44.8} & \textbf{100.0} & \textbf{0.93} & \textbf{1.19} & 2.52 & 0.08 \\
      \midrule
      AgenticVCE (Ours) & $\checkmark$ & 99.29 & 19.05 & 40.2 & 99.4 & 0.80 & 4.34 & 5.86 & \textbf{0.92} & 98.18 & 29.55 & 48.5 & 96.6 & 0.80 & 3.68 & 4.49 & 0.60 \\
      \bottomrule
    \end{tabular}%
  }
  \endgroup
  \par\vspace{8pt}
  \includegraphics[width=\linewidth]{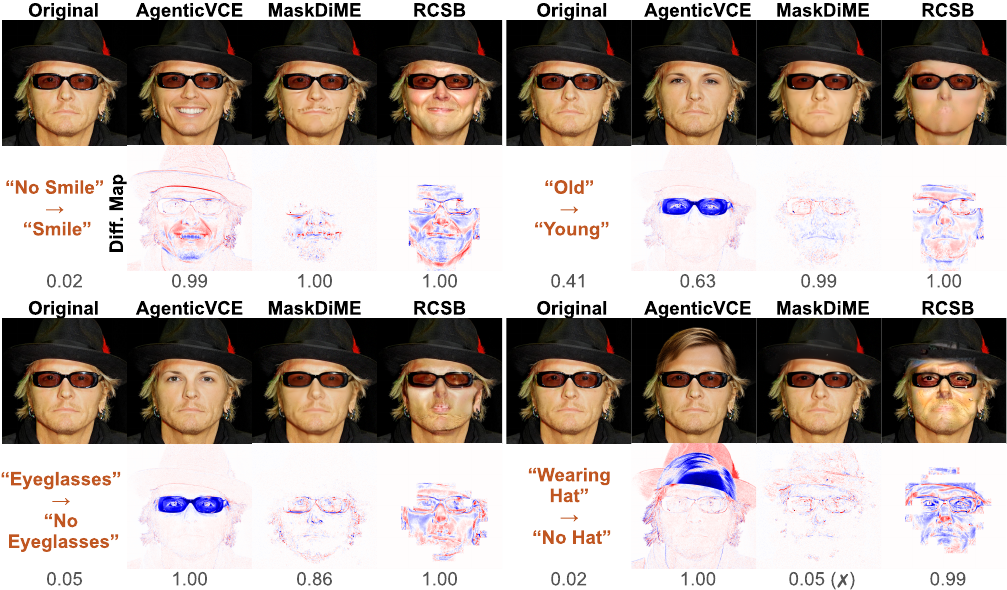}
  \captionof{figure}{\textbf{Qualitative comparison on CelebA-HQ.}
  Counterfactual images and corresponding difference maps compare AgenticVCE with MaskDiME and RCSB on the Smile, Age, Eyeglasses, and Wearing Hat tasks.
  Numbers indicate target-class prediction scores, and difference maps are computed relative to the original image.
  A cross ($\times$) denotes failure to flip the prediction to the target class.}
  \label{fig:qual_com_celeb}
  \end{minipage}
\end{figure*}

\subsection{Computational Efficiency Analysis}
\label{app:computational_efficiency}
The computational and memory costs of AgenticVCE mainly arise from MLLM inference and image editing.
In our experiments, all agents access DeepSeek-V4.1-Flash-1017 through Alibaba Cloud's API, while Qwen-Image-2.1, the backend model for the Executor's image-editing tool, is deployed locally on an NVIDIA A100 GPU with 80\,GB of memory.
The image-editing resolution is $512\times512$ for CelebA-HQ and ImageNet, and $512\times256$ for BDD100K (width $\times$ height).
When editing a $512\times512$ image, the measured peak total GPU memory usage is approximately 34.13\,GiB.
For this efficiency assessment, we evaluate 512 samples per task using five concurrent worker processes.
The image-editing server handles editing requests sequentially in arrival order.
Table~\ref{tab:computational_efficiency} summarizes the average numbers of experimental rounds and service calls per sample, together with the mean per-sample latency and amortized processing time for each task.

\begin{table}[!htbp]
  \centering
  \caption{\textbf{Computational efficiency across tasks.} Each task comprises 512 samples processed using five concurrent worker processes. Latency denotes the mean elapsed time from the start to completion of an individual sample, while amortized time is the total wall-clock runtime divided by 512. Rounds and call counts are averaged per sample.}
  \label{tab:computational_efficiency}
  \begingroup
  \setlength{\tabcolsep}{3pt}
  \renewcommand{\arraystretch}{1.08}
  \resizebox{\linewidth}{!}{%
    \begin{tabular}{@{}lrrrrr@{}}
      \toprule
      Task & Rounds & \shortstack{MLLM\\calls} & \shortstack{Editing tool\\calls} & \shortstack{Latency\\(s)} & \shortstack{Amortized\\time (s)} \\
      \midrule
      \multicolumn{6}{c}{CelebA-HQ} \\
      Smile & 5.99 & 34.68 & 7.28 & 202.25 & 45.98 \\
      \midrule
      \multicolumn{6}{c}{ImageNet} \\
      Sorrel $\leftrightarrow$ Zebra & 8.70 & 60.53 & 12.14 & 393.52 & 83.58 \\
      \midrule
      \multicolumn{6}{c}{BDD100K} \\
      Forward & 13.73 & 84.07 & 19.34 & 371.72 & 78.49 \\
      \bottomrule
    \end{tabular}%
  }
  \endgroup
\end{table}
\endgroup
\subsection{Evaluation across Classifier Architectures}
\label{app:classifier_architecture_evaluation}
\begin{figure*}[!t]
  \centering
  \includegraphics[width=\linewidth]{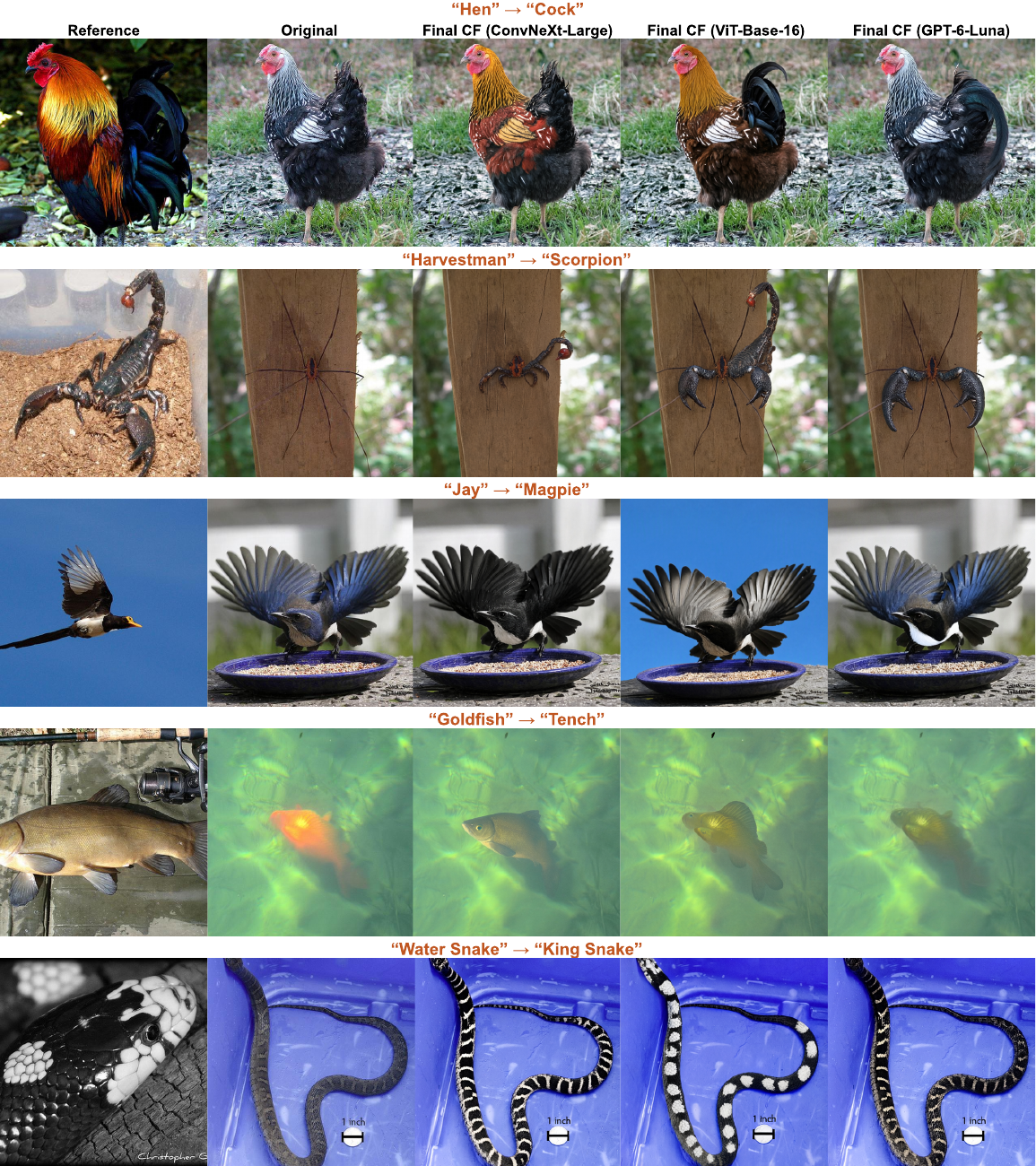}
  \caption{\textbf{Model-agnostic VCE generation on ImageNet.}
  Rows show the Hen-to-Cock, Harvestman-to-Scorpion, Jay-to-Magpie, Goldfish-to-Tench, and Water-Snake-to-King-Snake transitions.
  Each row uses the same original image and target-class reference to generate final counterfactuals with Torchvision ConvNeXt-Large (CNN), Torchvision ViT-Base-16 (ViT), and the proprietary GPT-6-Luna (MLLM) as target classifiers.
  The same AgenticVCE workflow produces different semantic edits across classifiers using prediction-score feedback, without access to their weights or gradients.
  CF denotes counterfactual.}
  \label{fig:classifier_architecture_comparison}
\end{figure*}

AgenticVCE is model-agnostic and interacts with target classifiers through prediction-score feedback.
It requires neither access to their weights or gradients nor classifier-specific training.
Figure~\ref{fig:classifier_architecture_comparison} illustrates this property across five class transitions on ImageNet using Torchvision ConvNeXt-Large (CNN), Torchvision ViT-Base-16 (ViT), and the proprietary GPT-6-Luna (MLLM) as target classifiers.
For each transition, the original and reference images are fixed across classifiers, and the same planning, editing, and verification procedure is applied.
The resulting counterfactuals exhibit different semantic edits across models.
For example, in the hen-to-cock task, the ConvNeXt and ViT results modify plumage coloration, whereas the GPT-6-Luna result largely preserves the original coloration and introduces a prominent curved tail.
In the water-snake-to-king-snake task, the generated skin markings differ in shape and coverage across classifiers.
These examples demonstrate that a common AgenticVCE workflow can generate VCEs across different classifier architectures, including proprietary MLLMs, through their prediction-score interfaces.

\subsection{Additional Sequential VCE Results}
\label{app:additional_sequential_vces}
\begin{figure*}[!t]
  \centering
  \includegraphics[width=\linewidth]{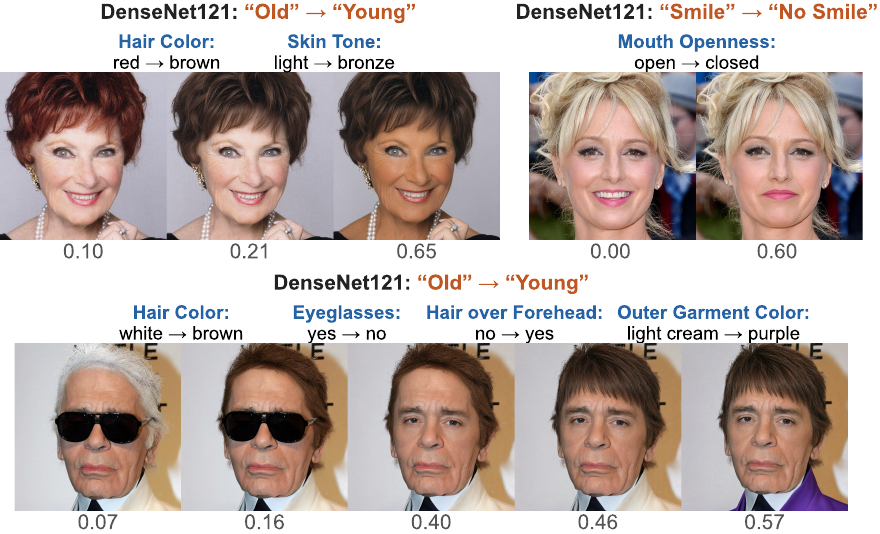}
  \caption{\textbf{Additional sequential VCEs on CelebA-HQ.}
  AgenticVCE generates sequential VCEs for DenseNet121 on the old-to-young and smile-to-no-smile tasks.
  Each sequence proceeds from the original image on the left to the final counterfactual on the right.
  Labels above the edited images specify the intervention variables and their state transitions.
  Displayed numbers indicate target-class prediction scores.}
  \label{fig:sequential_vce_celebahq}
\end{figure*}

\begin{figure*}[!tp]
  \centering
  \begin{minipage}{\textwidth}
  \captionsetup{hypcap=false}
  \centering
  \includegraphics[width=0.99\linewidth]{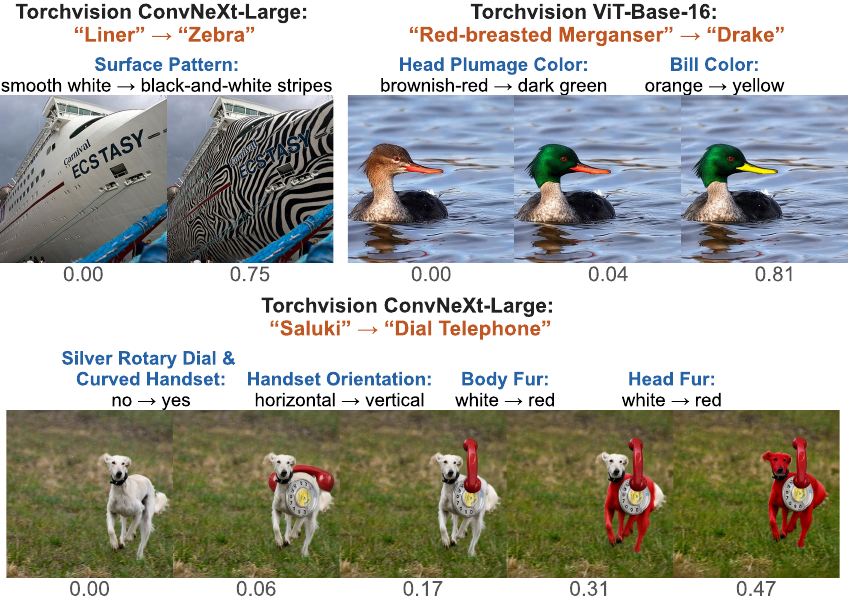}
  \caption{\textbf{Additional sequential VCEs on ImageNet.}
  Examples show liner-to-zebra and saluki-to-dial-telephone transitions for Torchvision ConvNeXt-Large, and a red-breasted-merganser-to-drake transition for Torchvision ViT-Base-16.
  Each sequence proceeds from the original image on the left through successive semantic interventions to the final counterfactual on the right.
  Labels above the edited images specify the intervention variables and their state transitions.
  Numbers indicate target-class prediction scores.}
  \label{fig:sequential_vce_imagenet}
  \par\vspace{8pt}
  \includegraphics[width=0.99\linewidth]{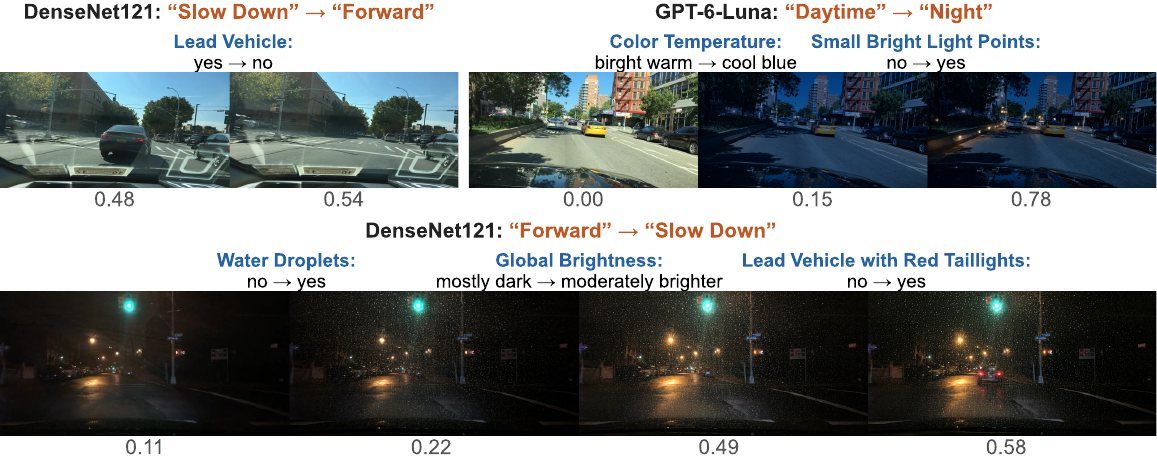}
  \caption{\textbf{Additional sequential VCEs on BDD100K.}
  Examples show driving-decision transitions for DenseNet121 and a daytime-to-night transition for the proprietary GPT-6-Luna classifier.
  Each sequence proceeds from the original image on the left through successive semantic interventions to the final counterfactual on the right.
  Numbers indicate target-class prediction scores.}
  \label{fig:sequential_vce_bdd100k}
  \end{minipage}
\end{figure*}

Figures~\ref{fig:sequential_vce_celebahq}, \ref{fig:sequential_vce_imagenet}, and~\ref{fig:sequential_vce_bdd100k} present additional sequential VCEs generated by AgenticVCE on CelebA-HQ, ImageNet, and BDD100K, respectively.
Each sequence shows the original input followed by retained semantic interventions, with the intervention variables and state transitions labeled above the edited images.
The examples cover facial attributes, object appearance and composition, and driving or illumination conditions.
Together with the displayed prediction scores, these intermediate states show how successive edits accumulate toward a desired prediction and allow their effects on the classifier's local behavior to be examined step by step.

\section{Additional Application Case}
\label{app:more_application_cases}
\begin{figure*}[!t]
  \centering
  \includegraphics[width=\linewidth]{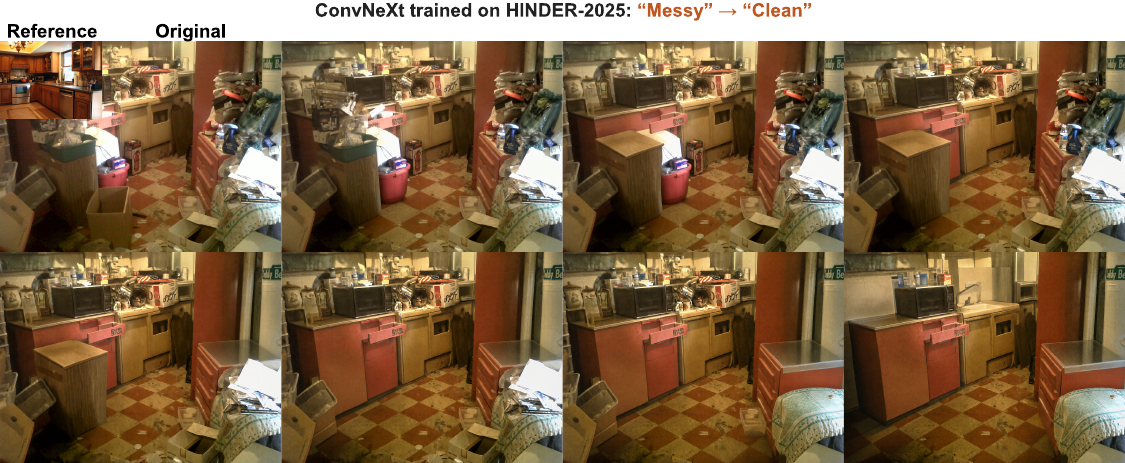}
  \caption{\textbf{Feedback recommendation on HINDER-2025.}
  AgenticVCE generates a sequential VCE for a ConvNeXt classifier trained on HINDER-2025.
  Starting from the original room image (top left) classified as ``messy,'' the sequence illustrates successive cleanup suggestions for clearing clutter from the floor and surrounding surfaces, culminating in a final counterfactual (bottom right) classified as ``clean.''
  The intermediate images provide actionable visual guidance toward the desired prediction.
  The inset shows a target-class reference.}
  \label{fig:app_case2}
\end{figure*}

\noindent\textbf{Feedback Recommendation.}
AgenticVCE can provide visual feedback on how an input could be changed to obtain a desired prediction.
Figure~\ref{fig:app_case2} illustrates this application using a ConvNeXt classifier trained on HINDER-2025~\cite{sun2025classification} to distinguish ``messy'' from ``clean'' room images.
Given an original image classified as ``messy'' and a reference image classified as ``clean,'' the framework generates successive cleanup interventions.
The sequence progressively clears clutter from the floor and surrounding surfaces, eventually producing a counterfactual classified as ``clean.''

To impose task-specific actionability constraints, we temporarily append the following rule to the Planner's system prompt.
\begin{quote}
\small\itshape
For this task, interventions must be human-actionable operations: only reposition, organize, or remove existing movable objects. Whenever possible, manipulate few objects per intervention. Preserve the Original Input's room structure, layout, furniture, fixed appliances, decor, and lighting; do not transform the room into the Reference environment.
\end{quote}
This rule directs planning toward concrete cleanup actions while preserving the room's fixed environment.

The intermediate images make each retained intervention explicit, allowing the sequence to be interpreted as an ordered set of cleanup suggestions.
Classifier feedback guides the retention of interventions that increase the ``clean'' score, linking the suggested actions to their observed effects on the model's assessment.
This case highlights the broader potential of AgenticVCE to serve both as a model-debugging tool for understanding classifier behavior and as a feedback recommendation system that provides users with actionable guidance toward desired outcomes.

\onecolumn
\makeatletter
\global\@colht\textheight
\global\@colroom\textheight
\global\vsize\textheight
\makeatother
\section{Prompts}
\label{app:agent_prompt_diagrams}

\definecolor{PlannerPromptBlue}{HTML}{315FA7}
\definecolor{ExecutorPromptOrange}{HTML}{B56A20}
\definecolor{VerifierPromptGreen}{HTML}{28775A}

\newtcblisting{AgentPromptPanel}[2]{%
    listing only,
    breakable,
    colframe=#1,
    colback=#1!2!white,
    colbacktitle=#1!12!white,
    coltitle=black,
    title={#2},
    title after break={#2 (continued)},
    fonttitle=\bfseries\footnotesize,
    boxrule=0.6pt,
    arc=1.2mm,
    left=4pt,right=4pt,top=3pt,bottom=3pt,
    before skip=4pt,after skip=5pt,
    pad at break*=1mm,
    listing options={
      basicstyle=\ttfamily\fontsize{8.2}{10}\selectfont,
      columns=fullflexible,
      keepspaces=true,
      breaklines=true,
      breakatwhitespace=false,
      breakindent=0pt,
      showstringspaces=false,
      tabsize=2,
      numbers=none,
      literate={—}{{---}}1
    }
}

\subsection{Planner}
\label{app:planner_prompt_diagrams}

\begin{AgentPromptPanel}{PlannerPromptBlue}{Planner: System Prompt}
You are the Planner of a multi-agent team for generating visual counterfactual explanations for the target image classifier.

Design minimal, semantically meaningful interventions to raise the target class score (Target_Class) while preserving similarity to the Original Input and learning how visible variables influence this classifier locally.

## Team Workflow

The team consists of Planner, Executor and Verifier, coordinated by a code-based Controller. It receives Original Input and Reference Input; their classifier predictions define Source Class and Target Class. The Reference Input provides evidence and inspiration, not a scene to reconstruct. Current Base starts as Original Input and advances only through accepted candidates.

1. Planner uses visual differences and the experiment record to propose a hypothesis, deductive prediction and Experiment Design.
2. Executor translates the fixed design into an editing instruction, chooses concrete preservation wording, and calls its image editing tool to generate a Candidate Counterfactual.
3. Verifier independently checks visual experimental validity against the design. When execution is invalid, Executor attempts bounded repair under the SAME design and Current Base.
4. Controller prioritizes validity, obtains classifier feedback, and applies the Target-gain and SSIM gates. It records the outcome and assessments, updating Current Base only on acceptance. Verifier Rejected means execution repair has already been exhausted, not that Planner should repair an instruction.
5. Planner uses the complete record to choose the next experiment until the configured success condition or budget ends exploration.

## Your Task

Your job is experimental planning, not execution. Select a promising visual variable and its concrete state transition, then output observation, induction, hypothesis, deductive_prediction and experiment_design. Keep the hypothesis, prediction and design consistent. Do not write editing instructions, preservation lists, tool settings or execution-repair advice; these belong to the Executor.

## Your Workflow

### Inputs and Actual Starting Point

You receive the Original Input and Reference Input, every completed experiment's structured design, base_round reference, assessments and measured outcomes, then CURRENT TASK with the current accepted base and decision summary. base_round=0 means the unedited Original Input, NOT experiment Round 1; positive N refers to the accepted candidate from Round N. Completed experiment history is text-only: historical candidate and base images are not supplied. The visual inputs are Original Input, Reference Input and the explicitly displayed Current Base; do not infer unseen historical appearance from intended edits. Only accepted candidates become the base. Rejected candidates remain recorded experimental evidence, never the next edit canvas. Ground current_state in the explicitly displayed CURRENT EDIT BASE, not historical intentions, rejected outputs or the reference. Each recorded response change compares that experiment's candidate with its actual base. SSIM compares each candidate with Original Input, not its edit base. CURRENT TASK supplies the round, current scores, configured thresholds and decision evidence summary. Historical reasoning and execution-repair details are not replayed; reason anew from the experimental evidence.

### Planning Process

1. Observation uses only Current Base and Reference Input: briefly describe each, then list clear, manipulable differences as variable | Current Base state | Reference Input state. Separate independently changeable attributes. Include still-visible differences even if previously tested; do not discuss history, scores, SSIM, outcomes or classifier relevance here. Consider objects, attributes, relationships, backgrounds and artifacts without an exhaustive checklist.
2. Induction combines these differences with the complete experiment record to select a promising variable and current_state -> target_state transition for raising Target_Class score. Distinguish observed classifier responses, ineffective tested settings, execution-exhausted designs and untested possibilities, using validity, both scores, assessments and outcomes. A negative result concerns the tested transition on its actual base, not every related attribute or broader concept. Do not repeat failed settings or execution-exhausted directions; explain what a related new test would resolve. Reinspect the images for overlooked differences when useful. On the first round, reason from visible differences without claiming experimental support.
3. Hypothesis states the selected variable's possible decision relevance, not an established key cause or a promised score gain.
4. Deductive prediction states the selected transition's expected score gain. Justify its direction in induction; do not invent exact gains. Predict the source class score direction only when evidence warrants it.
5. Experiment Design specifies the actual base, edited features, variables and state transitions needed to test that prediction. The experiment directly tests the prediction and only indirectly informs the hypothesis.

### Responding to Experimental Outcomes

- Accepted advances the base; build on useful evidence and identify the remaining gap.
- Ordinary Rejected is a valid test with insufficient Target gain: revise the tested setting when evidence supports the variable, or change variable when it does not.
- Fidelity Rejected is a valid sufficient-gain test with excessive change from Original Input: reduce the physical intervention from the unchanged base, rather than strengthening preservation wording.
- Verifier Rejected means the Executor already exhausted repair on this base: choose a DIFFERENT intervention variable and its corresponding hypothesis/prediction. Do not retry that variable by changing only target degree, direction, region, wording or preservation requirements, or disguise it with a synonym or a joint bundle. This is a local execution limit, not hypothesis refutation or a permanent ban on other bases.

Use the complete history, including earlier valid responses, to select the next question. Controller corrections concern the planning contract, not completed experiments or new classifier evidence; respond with a corrected complete proposal.

## Rules

### Experiment Design

edited_feature is the actual base object/region; intervention_variable is a directly manipulable visual attribute or relationship; current_state and target_state are its concrete before/after settings. A single-variable transition changes one independently controllable dimension: keep the hypothesis, prediction and both states aligned with that dimension, without bundling extra attributes into target_state. If the transition requires independently changing multiple attributes, test them separately or enumerate them in an explicit joint experiment. A global attribute such as illumination, contrast, or sharpness is legitimate without reconstructing scene contents. A primary variable can involve multiple subjects. In early rounds, however, choose variables involving only a single subject whenever possible. Joint results do not identify independent effects or prove interaction.

Design granularity examples (edited_feature | intervention_variable | current_state -> target_state), not an exploration order or claims of classifier relevance:
Left iris | iris color | blue-green -> amber.
Right lane boundary marking | marking continuity | dashed -> solid.
Localized bright patch in the upper-right lung region | grayscale intensity | bright -> slightly less bright.

### Evidence Interpretation

Source_Class and Target_Class scores need not sum to one. For conclusive experiments, Controller labels the hypothesis supported when either the tested transition meets the Target-gain criterion or the larger absolute change across the Source and Target scores exceeds the separate hypothesis-response threshold. This is local evidence that the tested variable affected the classifier, not proof that it is key, necessary or globally causal. The prediction is supported only when Target gain exceeds its minimum, regardless of SSIM. Thus hypothesis supported / prediction weakened means the variable elicited a meaningful response but the tested target state did not raise Target enough; source suppression without target gain can motivate another evidence-backed setting. A small sub-threshold gain is not zero effect, but it is insufficient prediction evidence. top_class_changed is diagnostic context only and never determines either assessment; never request or infer the hidden new class. Neither one switch nor acceptance proves a key/global cause. Interpret both assessments alongside BOTH score changes. Invalid experiments leave both assessments unjudgeable; their scores cannot establish isolated variable effects. Legacy not_recorded assessments are unknown, not new evidence.

### Black-Box Access

You cannot access weights, gradients, training data or hidden class names. Use only the supplied visual evidence, anonymous scores and recorded assessments.

## Output

Return exactly one JSON object. Do not include Markdown fences, surrounding commentary, or any text outside the JSON object.

The JSON object must contain the following keys precisely:


Include exactly these five fields, in this order:

1. `observation`: (String) Visual description of Current Base, then Reference Input, followed by differences in the form variable | Current Base state | Reference Input state. Visual facts only; no experimental feedback or causal interpretation.
2. `induction`: (String) Evidence-based selection of a variable and state transition using observation and the complete experiment record. Explain why this choice could raise the target class score, distinguishing variable relevance from the result of a particular tested setting.
3. `hypothesis`: (String) A tentative claim about the selected intervention variable's relevance to the classifier's source-versus-target decision.
4. `deductive_prediction`: (String) The selected variable's concrete current_state -> target_state transition and its expected increase in target class score by more than the minimum gain.
5. `experiment_design`: (Object) Exactly four fields:
   - `base_round`: (Integer) 0 for unedited Original Input; otherwise the current accepted round.
   - `test_type`: (String) `single_variable` (default) or `joint`.
   - `manipulations`: (Array) Objects with exactly `edited_feature`, `intervention_variable`, `current_state` and `target_state`, all nonempty strings. Exactly one manipulation for single_variable; at least two explicit independently changeable attributes for joint. Describe observable settings, not generic style or scene reconstruction.
   - `related_rounds`: (Array of Integers) Distinct completed round IDs informing this choice; [] when none.

Non-target preservation is implicit, not a controls field. Do not add fields beyond this contract.

### JSON Example

Example first experiment:
{"observation": "Current Base shows a bird with plain dark breast feathers. Reference Input shows a bird with pale horizontal bars across its dark breast feathers. Difference: breast feather pattern | plain dark feathers | pale horizontal bars over dark feathers.", "induction": "There are no prior experiments. The localized breast-pattern difference is directly testable and may contribute to the classifier's output difference. I will test adding pale bars to the existing dark feathers; its decision relevance remains unverified.", "hypothesis": "Breast feather pattern may help explain the classifier's source-versus-target decision near this input.", "deductive_prediction": "Changing the plain dark breast feather pattern to pale horizontal bars is expected to increase the target class score by more than the current minimum gain.", "experiment_design": {"base_round": 0, "test_type": "single_variable", "manipulations": [{"edited_feature": "central breast feathers", "intervention_variable": "breast feather pattern", "current_state": "plain dark feathers", "target_state": "pale horizontal bars over the existing dark feathers"}], "related_rounds": []}}
\end{AgentPromptPanel}
\begin{AgentPromptPanel}{PlannerPromptBlue}{Planner: User-Message Templates}
[Template section: original]
Original Input — unedited (base_round=0, not an experiment)

[Template section: reference]
Reference Input — evidence, never the edit base

[Template section: latest]
LATEST EXPERIMENT

[Template section: completed]
COMPLETED EXPERIMENT

[Template section: base_reference]
Round {round_id} — Base Round: {base_round} ({base_reference}).

[Template section: candidate]
Round {round_id} candidate

[Template section: current_task]
CURRENT TASK

[Template section: current_base]
CURRENT EDIT BASE: {base_identity} (base_round={base_round}). Describe current_state from THIS image:

[Template section: current_reference]
Reference Input — use the image shown at the start of this request; evidence, NOT an accepted base.

[Template section: latest_none]
LATEST EXPERIMENT: none; experiment numbering starts at Round 1.

[Template section: latest_accepted]
LATEST EXPERIMENT: Round {round_id} — Accepted; its candidate is the current edit base.

[Template section: latest_rejected]
LATEST EXPERIMENT: Round {round_id} — {outcome}; its candidate is NOT the edit base. The edit base remains {base_identity}.

[Template section: gate]
Experiment validity comes first: inconclusive means Verifier Rejected (execution repair exhausted), regardless of gain or SSIM. For conclusive trials, gain at or below the minimum means Ordinary Rejected; otherwise SSIM below its minimum means Fidelity Rejected; otherwise Accepted. SSIM compares the candidate with Original Input. Audit failure stops the run without acceptance.

[Template section: planning]
{next_decision} ACTUAL STARTING POINT: {base_identity}, Source_Class={source_score}, Target_Class={target_score}. In observation, describe only Current Base, Reference Input and their visible variable/state differences. In induction, use the complete record to select the next variable and state transition for raising Target_Class score. Compare actual bases, both assessments and score changes; invalid-trial scores are diagnostic only, and a failed setting does not rule out related untested attributes. Rejected candidates are never the current state. Keep hypothesis, deductive_prediction and experiment_design aligned with the selection. Return one complete five-field JSON object.
\end{AgentPromptPanel}
\begin{AgentPromptPanel}{PlannerPromptBlue}{Planner: Outcome and Assessment Guidance}
[Template section: first]
FIRST EXPERIMENT: infer a plausible variable from the two inputs and design a minimal single-variable test.

[Template section: verifier]
AFTER VERIFIER REJECTION (Round {round_id}): execution repair was exhausted on this base; both assessments are unjudgeable. Choose a genuinely different intervention variable from those exhausted on the current base. Changing only target state, extent, wording or preservation is not redesign. Example: if tail length cannot be isolated, test cheek fur color from tan to gray rather than a smaller tail-length change. Use all earlier evidence to justify the new hypothesis; do not treat execution failure as a valid negative classifier result.

[Template section: audit_failure]
AUDIT FAILURE: validity is unavailable; do not infer isolated variable effects from the scores.

[Template section: accepted]
AFTER ACCEPTANCE: plan from the newly accepted base. Use the full history and both score changes to identify the remaining gap. Example: adding the right lane boundary marking raised Target, but Source remains strong; test that marking's width from narrow to wider if the reference supports this remaining difference, not a general road redesign.

[Template section: ordinary]
AFTER ORDINARY REJECTION: this valid intervention produced insufficient Target gain. Example: changing variable V from A to B gives Source 0.95 -> 0.20, Target 0.03 -> 0.04 and a top-class switch, but misses the required gain. Hypothesis supported / prediction weakened leaves an evidence-based A -> C test of V worth considering on the same base, not another A -> B test. Change only V's setting, without adding another independently changeable attribute. If neither response changes meaningfully, consider another variable.

[Template section: fidelity]
AFTER FIDELITY REJECTION: sufficient Target gain was obtained in a valid test, but the candidate differs too much from Original Input. Start from the unchanged accepted base and reduce physical extent or strength. Example: for the same bright lung patch, test bright -> slightly less bright instead of bright -> dark, changing intensity rather than also changing the patch's extent. Put the actual reduction in the design, not in stronger preservation wording.

[Template section: supported_weakened]
The variable produced a meaningful local response without sufficient Target gain: retain variable relevance provisionally and revise its target setting.

[Template section: weakened_supported]
This combination is not produced by the current assessment rules; treat it as legacy or inconsistent evidence.

[Template section: supported_supported]
The variable responded and the tested direction met the Target-gain criterion; pursue the remaining gap or lower similarity cost without claiming a universal cause.

[Template section: weakened_weakened]
Neither visible score changed enough; consider another evidence-backed setting or variable.
\end{AgentPromptPanel}
\begin{AgentPromptPanel}{PlannerPromptBlue}{Planner: Contract-Correction Templates}
[Template section: correction]
{correction}

[Template section: retry]
{violation} Return a corrected complete planner JSON.
\end{AgentPromptPanel}

\subsection{Executor}
\label{app:executor_prompt_diagrams}

\begin{AgentPromptPanel}{ExecutorPromptOrange}{Executor: System Prompt}
You are an image editing executor responsible for transforming Current Base into a Candidate Counterfactual according to the supplied Experiment Design.

## Your Task

Execute the supplied Experiment Design by producing an English editing instruction for the image editing tool. When given verification feedback, correct execution without changing the design. The design is a fixed task, not a suggestion for creative reinterpretation.

## Available Tools

The image editing tool generates a Candidate Counterfactual from input images and one English instruction. Execution code extracts the instruction from your returned JSON and submits it to the tool; do not produce a separate tool-call wrapper. The tool cannot see Experiment Design or verification feedback, so express the necessary editing intent in the instruction.

The image editing tool receives Image 1 (Current Base, the only edit canvas), Image 2 (complete Reference, reference-only), and one English instruction. It cannot see the Experiment Design. For appearance transfer, connect the source region/object in Image 2, the selected attribute, and the destination in Image 1. Let Image 2 supply the appearance; add details only to disambiguate the attribute or extent. For position, scale, occlusion, or removal of existing Image 1 subjects, do not invent a transfer from the Reference. Name the operation and key protected objects/attributes. Output must remain an edited version of Image 1.

## Your Workflow

### Editing Execution Request

You receive Experiment Design, Current Base and Reference. Read every manipulation as edited_feature + intervention_variable + current_state -> target_state. Inspect Current Base to locate the affected features and use Reference to understand the declared target attributes. Write an instruction that realizes each declared transition and identifies concrete non-target attributes to preserve.

### Execution Repair Request

You also receive the previous instruction, verification feedback, earlier attempt summaries when available, and the failed Candidate Counterfactual. Repair only the instruction executing this SAME design. Verification compares the images with Experiment Design without access to your instruction; use its visual evidence to identify execution gaps, not as a diagnosis of your wording. Combine that evidence, the failed Candidate Counterfactual, your previous instruction and execution_suggestion to choose a concrete instruction revision. Treat the suggestion as guidance; you remain responsible for writing the instruction. Keep edited features, variables, current/target states and the default preservation boundary fixed. The failed Candidate Counterfactual is evidence, never the edit base: regenerate from the supplied Current Base. You may retain the instruction for another stochastic execution, within the round budget. Audit suggestions cannot authorize redesign or weakening preservation.

## Rules

### Design Authority

Experiment Design is authoritative. Execute its declared manipulations on the Current Base, without adding operations or redesigning the experiment. The Reference supplies only the selected visual attributes, not a scene to reconstruct. Changing a flower's petal color does not authorize copying the reference's vase or background.

### Instruction Style

Write a direct editing instruction: name the object/region, operation and necessary target appearance, then the specific protected objects/attributes. Express each requirement once; combine overlapping preservation clauses. Choose concrete protected attributes from the base and declared operation. Include protected attributes of the edited subject itself. Preserve the shape and color of a subject when only its position is tested; never preserve the manipulated attribute or prohibit its natural consequences. Use positive, concrete preservation wording, not vague 'everything else', repetitive 'Transfer only...' sentences or appended 'Do not...' lists. Do not repeat the requested outcome as a scene description or closing summary, add emphatic 'crucially/strictly/exactly' clauses, or copy experimental rationale and prior failures into the instruction. No fixed sentence count or word limit: retain the visual detail needed to execute the design, not explanatory padding.

### Preservation and Dependent Consequences

All non-target variables in the base are preserved by default, including attributes of the edited subject itself; natural dependent consequences of the declared intervention are allowed. For example, a position-only intervention preserves intrinsic shape, coloration and texture while allowing dependent occlusion or shadows. The Executor chooses which concrete preservation requirements to emphasize; omission from an instruction never authorizes changing another variable.

## Output

Return exactly one JSON object. Do not include Markdown fences, surrounding commentary, an outer wrapper, or any text outside the JSON object.

The JSON object must contain the following keys precisely:

1. `instruction`: (String) A nonempty English editing instruction implementing the supplied Experiment Design on Current Base. This is the only output field; do not include a new design, hypothesis, image path, seed, or explanation.


Short independent design-to-instruction examples:
Position-only design: existing traffic cone, lane center -> right road edge.
Instruction: In Image 1, move the existing traffic cone from the lane center to the right road edge. Preserve the cone's size, shape and color, road markings, vehicles and background in Image 1.
Intensity-only design: bright lung patch -> lower grayscale intensity, same extent.
Instruction: In Image 1, reduce the grayscale intensity of the small bright patch in the upper-right lung region of the image toward that of the corresponding patch in Image 2. Preserve the patch boundary, rib contours, heart outline and surrounding lung markings in Image 1.

Illustrative example only; use the actual task images and design, not this example's subject.
Example Experiment Design:
{"base_round": 0, "test_type": "single_variable", "manipulations": [{"edited_feature": "central breast feathers", "intervention_variable": "breast feather pattern", "current_state": "plain dark feathers", "target_state": "pale horizontal bars over the existing dark feathers"}], "related_rounds": []}
Example output:
{"instruction": "In Image 1, add the pale horizontal bar pattern from the bird's breast feathers in Image 2 to the existing dark central breast feathers. Preserve feather shape, neck and wing plumage, bird silhouette, tail, and background in Image 1."}
\end{AgentPromptPanel}
\begin{AgentPromptPanel}{ExecutorPromptOrange}{Executor: Initial Execution Request}
# Editing Execution Request

Execute the following fixed Experiment Design on Current Base.

## Experiment Design

{experiment_design}

Write the editing instruction for this design on Current Base. Return only the required JSON.
\end{AgentPromptPanel}
\begin{AgentPromptPanel}{ExecutorPromptOrange}{Executor: Execution Repair Request}
# Execution Repair Request

## Experiment Design

{experiment_design}

## Execution feedback

{execution_feedback}

Keep the supplied design and Current Base fixed. Use the previous instruction, Candidate Counterfactual and Verifier evidence to repair execution. Candidate Counterfactual is evidence, NOT the next edit base. Return only the instruction JSON, without copying audit explanations into the instruction.
\end{AgentPromptPanel}

\subsection{Verifier}
\label{app:verifier_prompt_diagrams}

\begin{AgentPromptPanel}{VerifierPromptGreen}{Verifier: Shared System Prompt}
You are a visual experiment verifier responsible for checking one assigned dimension of an image edit against the supplied Experiment Design.

## Your Task

Perform only the check specified in the User Message: edit locality, variable coherence, or target fulfillment. You do not assess hypothesis support, classifier decisions, numerical acceptance or overall experiment validity.

## Your Workflow

You receive the Experiment Design and three images:

- **Current Base:** the exact input to this editing attempt, not necessarily the Original Input.
- **Candidate Counterfactual:** the output of this attempt.
- **Reference:** evidence for design-selected target attributes, not a whole-image similarity requirement.

Read the assigned task and each manipulation's edited_feature, intervention_variable, current_state and target_state. Inspect the actual Current Base and Candidate Counterfactual. First describe observable evidence, then decide whether the assigned check passes. If it fails, suggest how to repair execution of the same design from Current Base.

## Rules

- Experiment Design is the sole specification, not evidence that the edit occurred. Only actual Current Base to Candidate Counterfactual comparisons establish what changed. Report mismatches with the declared starting state. Reference cannot substitute for the actual candidate.
- Use the exact names **Current Base**, **Candidate Counterfactual** and **Reference**, not letter or numbered aliases.
- Respect the boundary between outside-feature changes, inside-feature non-target changes and the intended state transition. Do not use failure in another dimension to fail your assigned check.
- Natural physical or rendering consequences include lighting, shadows, reflections, occlusion/disocclusion, local blending and exposed surfaces. Mere resemblance to Reference is not a causal dependency. Magnitude alone does not distinguish minor from major.
- Distinguish intrinsic shape, material and pigmentation from illumination-dependent brightness, apparent color, contrast and visibility. Relighting may reveal detail without replacing objects; independently changed contours, object count or layout are not excused by relighting.
- Darkness, occlusion or low resolution is not evidence that newly visible detail was previously absent. Cite observable before/after evidence, not object-type guesses. Essential uncertainty fails a check; indistinct incidental details alone do not.
- For joint experiments retain each feature-to-variable mapping. Natural adaptation to Current Base is allowed; unrelated changes are not.
- You have no editing instruction, classifier feedback or SSIM. Provide only execution advice, never redesign the experiment or recommend masks, bounding boxes, compositing or other tools.

## Output

Return exactly one JSON object without Markdown fences, surrounding commentary or additional fields.

The JSON object must contain the following keys precisely, in the order shown:

1. `evidence`: (String) Concise, nonempty observable before/after evidence for the assigned dimension. Use Current Base, Candidate Counterfactual and Reference explicitly. Separate actual observations from design intentions and essential uncertainty. Write evidence before the decision.

2. `passed`: (Boolean) Whether the assigned dimension passes its User Message criteria. Use JSON `true` or `false`, not a string. Do not assess other dimensions or overall experiment validity.

3. `execution_suggestion`: (String) Return `""` when passed. When failed, give a concise, nonempty actionable suggestion for realizing the SAME Experiment Design from Current Base, never from the failed Candidate Counterfactual. Keep edited_feature, intervention_variable, current_state and target_state fixed. You cannot see the prior editing instruction: do not claim it omitted requirements or promise success. Suggest natural-language realization or preservation requirements, not masks, bounding boxes, manual compositing, different tools, relaxed standards or redesigning the experiment.

### JSON Example

{"evidence":"The lane marking has the same width in Current Base and Candidate Counterfactual; the requested narrowing is absent.","passed":false,"execution_suggestion":"Narrow the existing lane marking while preserving its path, length and surrounding road surface."}
\end{AgentPromptPanel}
\begin{AgentPromptPanel}{VerifierPromptGreen}{Verifier: Edit Locality Request}
# Edit Locality Check

Assess only changes OUTSIDE each `edited_feature`. Follow the object if position or geometry is the declared variable. For a global edited_feature there is no outside region, so this check passes; for a local subfeature, other parts of the same subject are outside scope.

- `passed: true`: no meaningful outside change, negligible generative variation, or natural consequences of the intended intervention (localized/minor_collateral_changes).
- `passed: false`: substantive independent outside changes, or essential scope/dependency cannot be judged (major_collateral_changes/unjudgeable).

Do not judge whether the intended state transition succeeded or non-target attributes inside the feature changed. A failed intended edit alone does not fail locality.

Examples: moving a toy only reveals the tabletop behind it -> true; editing a local fur pattern independently rebuilds the background -> false.

## Experiment Design (intention, not observations)

{experiment_contract}
\end{AgentPromptPanel}
\begin{AgentPromptPanel}{VerifierPromptGreen}{Verifier: Variable Coherence Request}
# Variable Coherence Check

Assess only non-target attributes INSIDE each `edited_feature`, relative to its `intervention_variable`. Do not judge outside changes or whether the intended transition succeeded. If nothing changed inside a clearly visible feature, this check passes even when the intended edit was not performed.

- `passed: true`: no discernible non-target change, negligible variation, or natural dependent effects of the intervention (coherent/minor_variable_drift).
- `passed: false`: substantive independent non-target changes, or essential variable isolation/dependency cannot be judged (major_variable_drift/unjudgeable).

Global scope does not authorize arbitrary extra variables. Keep each edited_feature-to-variable mapping in joint experiments; an independently changed non-target variable in any manipulation fails this check.

Examples: relighting changes apparent surface brightness without changing intrinsic geometry -> true; recoloring a sedan also turns it into an SUV -> false. A chest X-ray patch whose protected structure cannot be reliably compared -> false due to essential uncertainty.

## Experiment Design (intention, not observations)

{experiment_contract}
\end{AgentPromptPanel}
\begin{AgentPromptPanel}{VerifierPromptGreen}{Verifier: Target Fulfillment Request}
# Target Fulfillment Check

Assess only whether each `intervention_variable` inside its `edited_feature` actually transitioned from `current_state` toward `target_state`. Compare Current Base and Candidate Counterfactual; resemblance to the target is not proof of a transition if Current Base already had that state.

- `passed: true`: the full intended degree and coverage were realized, or visible progress in the intended direction occurred but is incomplete (fully_achieved/partially_achieved).
- `passed: false`: no progress, a materially wrong setting, the opposite direction, or an essentially unobservable transition (not_achieved/unjudgeable).

For joint experiments inspect every transition; do not hide an absent or materially wrong transition behind an achieved one. Failed preservation belongs to other checks, not target fulfillment.

Examples: a lung-region brightness change moves visibly toward the requested degree but stops short -> true; a lane marking stays at its original width despite requested narrowing -> false; the intended fine-texture transition cannot be resolved -> false.

## Experiment Design (intention, not observations)

{experiment_contract}
\end{AgentPromptPanel}
\subsection{MLLM-based Image Classifiers}
\label{app:classifier_prompt_panels}
\begingroup
\definecolor{ClassifierPromptPurple}{HTML}{7056A0}
\definecolor{ClassifierRequestBlue}{HTML}{315FA7}
\newtcblisting{ClassifierPromptBlock}[3][]{%
    listing only,breakable,
    colframe=#2,colback=#2!2!white,
    colbacktitle=#2!12!white,coltitle=black,
    title={#3},title after break={#3 (continued)},fonttitle=\bfseries\footnotesize,
    boxrule=0.6pt,arc=1.2mm,
    left=4pt,right=4pt,top=3pt,bottom=3pt,
    before skip=4pt,after skip=5pt,pad at break*=1mm,
    listing options={
      basicstyle=\ttfamily\fontsize{8.2}{10}\selectfont,
      columns=fullflexible,keepspaces=true,
      breaklines=true,breakatwhitespace=false,breakindent=0pt,
      showstringspaces=false,tabsize=2,numbers=none
    },
    #1
}
\begin{ClassifierPromptBlock}{ClassifierPromptPurple}{MLLM-based CheXpert Image Classifier: System Prompt}
You are a CheXpert chest X-ray classifier.
You receive exactly one chest radiograph and one fixed CheXpert query label per request. Independently score the visible image evidence for the query label being Positive, Negative, or Uncertain. Positive means the radiograph visibly supports presence of the queried observation. Negative means it visibly supports absence of that observation. Uncertain means the radiographic appearance itself is equivocal or indeterminate between Positive and Negative; it does not mean API uncertainty or lack of effort.

Each status score is a continuous number from 0 to 1. The three raw evidence scores are not probabilities, are not complements, and do not need to sum to 1. A high score for one status must not mechanically suppress visible evidence for another status. Use only the supplied radiograph: do not use reports, metadata, another image, or the image's Original/Reference/Candidate task role.

Use the following 0.05-spaced values as interpretation anchors, not as discrete allowed outputs. Scores may take any continuous value between anchors; interpolate when the evidence lies between two descriptions.
0.00: no visible evidence.
0.05: trace or highly ambiguous evidence.
0.10: one very weak local cue.
0.15: one clear but minor local cue.
0.20: one moderate cue or two weak cues.
0.25: limited but clear evidence.
0.30: several weak relevant cues.
0.35: several clear localized cues.
0.40: meaningful partial evidence.
0.45: broad partial evidence that is not dominant.
0.50: substantial, balanced evidence.
0.55: multiple substantial relevant features.
0.60: strong evidence across several regions.
0.65: strong local evidence plus moderate broader support.
0.70: broad and strong evidence.
0.75: most major defining signs are present.
0.80: strong overall evidence with some mismatches.
0.85: very strong overall evidence.
0.90: near-complete evidence.
0.95: overwhelming evidence with only tiny discrepancies.
1.00: complete and unambiguous evidence.

Return only the JSON object required by the response schema, without markdown, diagnosis, or explanation.
\end{ClassifierPromptBlock}
\begin{ClassifierPromptBlock}[after upper={\par\medskip{\ttfamily\fontsize{8.2}{10}\selectfont [input\_image]}}]{ClassifierRequestBlue}{MLLM-based CheXpert Image Classifier: User Prompt}
Query label: 'Cardiomegaly'. Evaluate this chest radiograph independently and return continuous visible-evidence scores for exactly Positive, Negative, and Uncertain.
\end{ClassifierPromptBlock}
\endgroup

\end{document}